\documentclass[11pt]{article}

\usepackage[preprint]{acl}

\usepackage{amsmath,amsfonts,bm}

\def\eqref#1{equation~\ref{#1}}

\def\1{\bm{1}}

\DeclareMathAlphabet{\mathsfit}{\encodingdefault}{\sfdefault}{m}{sl}
\SetMathAlphabet{\mathsfit}{bold}{\encodingdefault}{\sfdefault}{bx}{n}

\newcommand{\KL}{D_{\mathrm{KL}}}

\usepackage{times}
\usepackage{latexsym}

\usepackage[T1]{fontenc}

\usepackage[utf8]{inputenc}

\usepackage{microtype}

\usepackage{inconsolata}

\usepackage{graphicx}

\usepackage{wrapfig}
\usepackage{needspace}
\usepackage{array}
\usepackage{booktabs}
\usepackage{multirow}
\usepackage{makecell}
\usepackage[table,dvipsnames]{xcolor} %
\usepackage{algorithm}
\usepackage{algorithmic}
\usepackage{graphicx}
\usepackage{subcaption}
\usepackage{soul}
\usepackage{amsmath,amssymb,amsthm}
\usepackage{multirow}

\usepackage[most]{tcolorbox}
\definecolor{casegray}{RGB}{235,235,235}
\definecolor{oursblue}{RGB}{25,70,180}
\definecolor{baselinered}{RGB}{190,40,40}
\newtcolorbox{casebox}[1]{
    enhanced,
    breakable,
    width=\linewidth,
    center,
    colback=white,
    colframe=casegray,
    colbacktitle=casegray,
    coltitle=white,
    fonttitle=\bfseries\small,
    fontupper=\small,
    title=#1,
    boxrule=0.6pt,
    arc=2pt,
    left=4pt,
    right=4pt,
    top=3pt,
    bottom=3pt,
    titlerule=0pt,
    before skip=5pt,
    after skip=6pt
}

\theoremstyle{plain}
\newtheorem{theorem}{Theorem}[section]

\theoremstyle{definition}

\newcommand{\method}{\textsc{PGDD}}

\usepackage{xcolor}

\usepackage{ragged2e}
\definecolor{stepblue}{RGB}{0,70,200}
\definecolor{speedorange}{RGB}{230,110,0}
\definecolor{oursbg}{RGB}{255,250,220}

\newcommand{\resultcell}[3]{%
    \makecell{
        #1\\[-1pt]
        {\scriptsize
        \textcolor{stepblue}{#2}\,
        \textcolor{speedorange}{(#3$\times$)}
        }
    }%
}

\newcommand{\ourscell}[3]{%
    \cellcolor{oursbg}%
    \resultcell{#1}{#2}{#3}%
}

\title{Supporting Tokens First: Dirichlet Prior-Guided Decoding for Diffusion Language Models}

\author{
  Ruowen Qu \\
  Queen Mary University of London \\
  \texttt{r.qu@qmul.ac.uk}
  \And
  Ziquan Liu \\
  Queen Mary University of London \\
  \texttt{ziquan.liu@qmul.ac.uk}
}

\begin{document}
\maketitle

\begin{abstract}
Unlike auto-regressive language models, diffusion language models (DLMs) iteratively refine masked sequences and can reveal multiple positions in parallel, offering the potential for faster generation. However, unresolved positions can remain conditionally dependent, making parallel decoding potentially unreliable. Explicitly modelling these dependencies through latent-variable inference is computationally expensive. Existing DLM decoding strategies primarily rely on instance-level signals, such as model confidence or attention, which can be noisy indicators of a token’s influence on subsequent predictions. To address these limitations, we hypothesize the existence of supporting tokens that, when revealed early, reduce conditional dependence among the remaining masked positions. Under an idealised Bayesian latent-variable model, we show that prioritising tokens with greater prior support can reduce residual dependence in expectation. Building on this insight, we propose Prior-Guided Diffusion Decoding (\method), a training-free framework that exploits stable, population-level vocabulary statistics to identify candidate supporting tokens without costly latent-variable inference. Specifically, an answer-free Dirichlet Prior Bank captures query-conditioned vocabulary priors from an external corpus, which are combined with the DLM's current predictions through a Dirichlet posterior update to guide token commitment. %
Empirical analysis corroborates that decoding higher-prior tokens reduces residual conditional dependence and enables more reliable parallel decoding. Experiments on mathematical reasoning, code generation, and planning demonstrate improved generation quality and decoding efficiency with limited computational overhead compared with recent baselines.

\end{abstract}

\section{Introduction}
Diffusion language models (DLMs) have the potential for faster and more flexible reasoning than auto-regressive counterparts, as they predict and reveal multiple positions and tokens in parallel~\citep{llada8b,MDLM,Dream7b}. However, this flexibility has been proved to harm model capability during both training and inference-time sampling~\citep{FlexibilityTrap,fastdllm}. In particular, positions decoded in parallel are not necessarily independent, and unresolved tokens may still depend on information from one another. Decoding such conditionally dependent tokens together can introduce factorization errors and lead to suboptimal generation performance~\citep{fastdllm,optimal26chen,dmitriev26efficient}.
\begin{figure*}[t]
    \centering
    \vspace{-0.4cm}
    \includegraphics[width=0.98\textwidth]{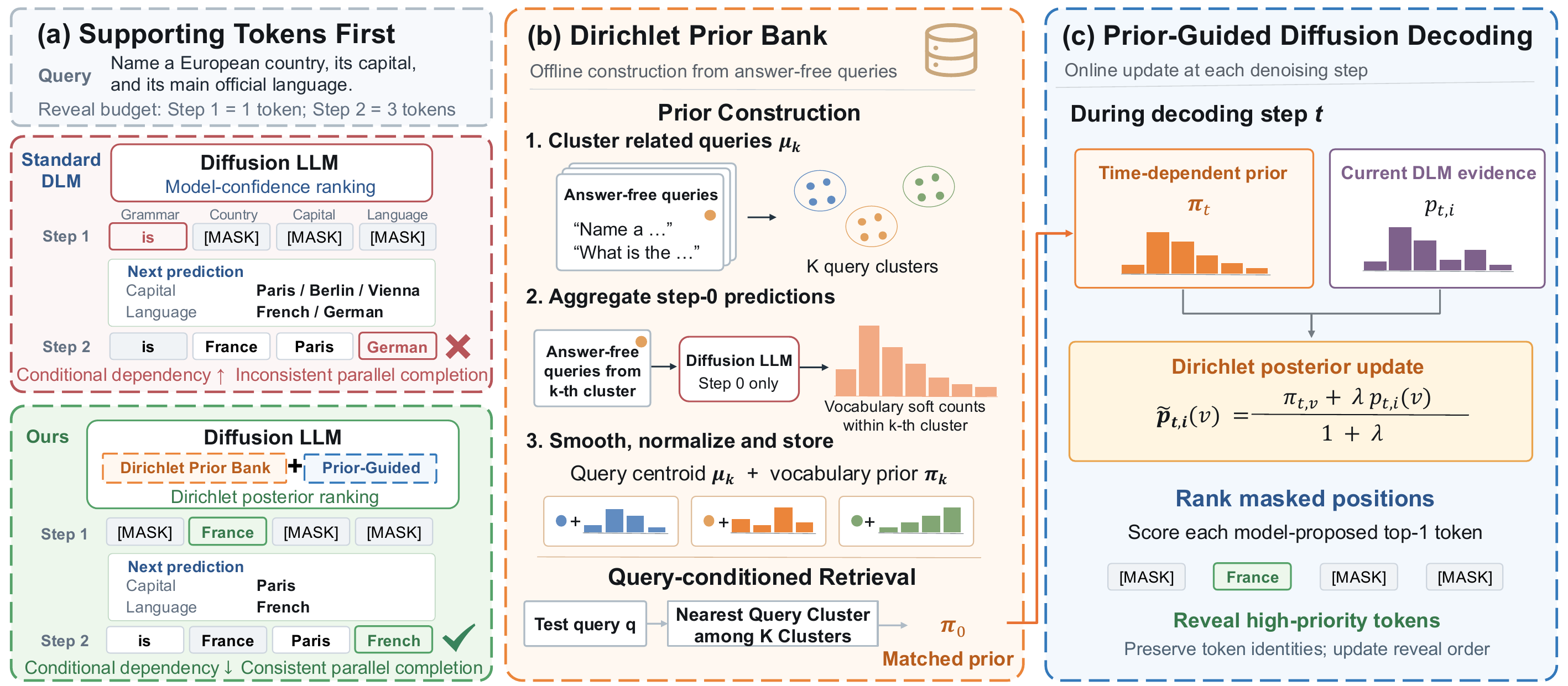}
   \vspace{-0.1cm}
   \caption{Overview of prior-guided diffusion decoding. \textbf{(a) Supporting Tokens First.} An illustrative example shows how revealing \emph{France} before \emph{is} supports consistent parallel completion under the same budget. \textbf{(b) Dirichlet Prior Bank.} Cluster-level vocabulary priors are constructed from step-$0$ predictions on answer-free queries and retrieved for each test query. \textbf{(c) Prior-Guided Diffusion Decoding.} A Dirichlet posterior update combines the annealed prior with DLM evidence to guide commitment order while preserving model-proposed token identities.}
    \vspace{-0.4cm}
\label{fig:mainfig}
\end{figure*}

To mitigate errors caused by conditional dependencies in DLM sampling, existing work schedules decoding using model-internal signals such as token probability~\citep{cai2026confidence,fastdllm} and attention scores~\citep{li2026breaking}. While both approaches improve empirical sampling efficiency, they rely primarily on information extracted from the current inference instance. Confidence-based criteria can be sensitive to instance-level predictive uncertainty, whereas attention-based approaches may require additional training. More importantly, these signals do not directly indicate which tokens are most useful for resolving conditional  dependencies among the remaining masked positions. Prediction confidence describes how certain the model is about a token at a given position, but a highly confident token is not necessarily the most informative one for subsequent predictions.

In this paper, we introduce a Bayesian latent-variable view of DLM decoding and propose a simple and effective training-free decoding method. The premise is that a substantial fraction of token dependencies is mediated by shared latent structure. Rather than explicitly inferring this latent structure, we consider a set of \emph{supporting tokens} that are saliently informative about this structure. Decoding such tokens with higher priority can reduce uncertainty over the latent state, weaken residual dependencies among the remaining positions, and consequently reduce the factorization error incurred by parallel sampling.

We use an external collection of task-related queries without answers to estimate a population-level prior over tokens. This prior captures patterns of token usage across queries that a single decoding trajectory cannot reveal. Our hypothesis that tokens with high prior probabilities are supporting tokens is corroborated in our empirical analysis. At inference time, this prior is combined with the DLM's contextual predictions to prioritize informative supporting positions. By prioritizing tokens that are informative about the shared latent structure, PGDD aims to reduce conditional dependence among the remaining masked positions. Our main contributions are as follows.

\begin{itemize}
\item We introduce a \emph{Bayesian view of supporting tokens}, hypothesizing that prioritising informative tokens can reduce conditional dependence among unresolved positions. Under an idealised latent-variable model, we show that prior-weighted token selection reduces residual dependence in expectation, motivating an efficient alternative to explicit latent-variable inference.

\item We propose \emph{Prior-Guided Diffusion Decoding} (\method{}, Fig.~\ref{fig:mainfig}), a training-free framework that exploits stable, population-level vocabulary statistics to identify candidate supporting tokens. An answer-free \emph{Dirichlet Prior Bank (DPB)} provides query-conditioned priors, which are combined with instance-level DLM predictions through a Dirichlet posterior update to guide reveal order, without additional model forward passes or retraining.

\item We empirically validate the supporting-token hypothesis, showing that higher-prior tokens yield greater confidence gains early in denoising and that prior-guided decoding reduces residual conditional dependence. Across mathematical reasoning, code generation, and planning tasks, \method{} improves generation quality and decoding efficiency with limited computational overhead.
\end{itemize}

\section{Related Work}
\label{sec:relatedwork}
\paragraph{Diffusion Language Models and Decoding.}
Diffusion language models generate text by iteratively denoising
masked tokens rather than through left-to-right
factorization~\citep{llada8b,Dream7b,MDLM}. Parallel token
generation makes position selection central to inference.
Existing strategies include fixed-count unmasking~\citep{llada8b},
confidence-threshold decoding~\citep{liang2026focus},
entropy-based selection~\citep{Dream7b},
margin-based selection~\citep{Prophet}, and
stability-based commitment~\citep{AHD,chen2026stdec}.
Recent work also considers cross-position dependencies.
PUNT~\citep{PUNT} uses contextual independence tests to
identify jointly unmaskable positions and removes
lower-confidence positions from conflicting groups,
while CLAD~\citep{CICs} uses attention-guided dependencies
among high-confidence token clusters to coordinate parallel
commitment. Other approaches improve inference efficiency
through delayed KV caching~\citep{ma2026dkv,liu2025dllm},
block-wise approximate KV caching with confidence-aware
parallel decoding~\citep{fastdllm}, adaptive parallel
decoding~\citep{apd}, and self-distillation~\citep{xu2026temporal}.
These methods primarily rely on potentially noisy instance-level
signals. In contrast, our work uses an external, query-conditioned
vocabulary prior to prioritize informative tokens and reduce
residual dependence during denoising. %

\paragraph{Training-Free Inference and Bayesian Priors.}
Language model predictions can be augmented at inference time without updating model parameters, for example through continuous caches or nearest-neighbour retrieval to provide richer contextual information ~\citep{grave2016improving,khandelwal2019generalization,shi2024reference}. {In contrast, our method stores domain-specific information as a vocabulary-level prior to avoid the memory overhead of additional context tokens and reduce DLM inference-time errors resulting from conditional dependencies. We use Dirichlet priors as a representation for such information, where prior mass can be interpreted as pseudo-counts and combined with categorical distributions during DLM inference through a Bayesian update~\citep{zhai2004study,malinin2018predictive}. }

\section{Method}
\label{sec:method}

Fig.~\ref{fig:mainfig} provides an overview of \method{}, a training-free decoding framework that uses a query-conditioned vocabulary prior constructed from answer-free queries to guide the reveal order of supporting tokens while preserving the model's token predictions and parameters. The following sections introduce the Bayesian view of supporting tokens (Sec.~\ref{sec:m1}), the answer-free DPB (Sec.~\ref{sec:m2}), and prior-guided diffusion decoding (Sec.~\ref{sec:m3}).

\subsection{A Bayesian View of Supporting Tokens in DLMs}
\label{sec:m1}

\paragraph{Masked Diffusion Language Models.} 
Masked diffusion language models generate text by iteratively denoising a masked answer region and progressively revealing its tokens~\citep{llada8b,Dream7b}. Let $q$ denote an input query, $\texttt{[MASK]}$ the mask token, and $L$ the generation length. The initial sequence is
\setlength{\belowdisplayskip}{2.0pt}
\setlength{\belowdisplayshortskip}{2.0pt}
\setlength{\abovedisplayskip}{2.0pt}
\setlength{\abovedisplayshortskip}{2.0pt}
\begin{equation}
\mathbf{x}_0=
q \oplus \texttt{[MASK]}^L .
\end{equation}
At denoising step $t$, let $W_t$ denote the set of revealed answer positions and $M_t$ the remaining masked positions. For each unresolved position $i\in M_t$, the model predicts a distribution over the vocabulary $\mathcal{V}$, conditioned on the query and the currently revealed answer tokens
\begin{equation}
p_{t,i}(v)=
p_\theta\left(X_i=v\mid q,X_{W_t}\right),
\quad v\in\mathcal{V},
\label{eq:dlm_prediction}
\end{equation} 
where $\mathcal{V}$ denotes the vocabulary and $V=|\mathcal{V}|$ its size. The decoder then determines which masked positions are revealed at the current step. Existing DLM decoders use rules such as random position selection or model confidence to determine the reveal order ~\citep{llada8b,Dream7b,fastdllm}. For example, confidence-based decoding prioritizes positions whose current token predictions have high confidence, while uncertain positions remain masked for later denoising. Since each newly revealed token becomes part of the conditioning context for subsequent predictions, the reveal order can change the conditional dependencies among the remaining masked positions.

For a selected position $i$, the token identity is still determined by the original DLM distribution. Under top-1 decoding, 
\begin{equation} \hat v_{t,i} = \arg\max_{v\in\mathcal{V}} p_{t,i}(v), \quad x_{t+1,i} = \hat v_{t,i}. \label{eq:dlm_top1} 
\end{equation} 
Selected positions are committed, while the remaining positions stay masked and are predicted again at the next denoising step. The decoding problem is therefore not only which token the DLM predicts, but also which predicted positions should be committed first.

\paragraph{Conditional dependence and supporting tokens.}
Although diffusion decoding allows multiple masked positions to be committed in parallel, the predictions at unresolved positions can still be conditionally dependent. For two positions $j,k\in M_t$, we quantify how much revealing $X_j=x_j$ changes the predictive distribution at position $k$ by
\begin{multline}
C_{j\rightarrow k}(W_t)=D_{\mathrm{KL}}\Big(p_{\theta}\big(X_k \mid q,X_{W_t},X_j=x_j\big)\,\\\Vert\,
p_{\theta}\big(X_k \mid q,X_{W_t}\big)\Big).
\label{eq:conditional_dependence}
\end{multline}
A larger value indicates stronger conditional dependence between the two positions. If dependent positions are committed in parallel from the same model prediction, the prediction at $k$ cannot incorporate the information provided by $x_j$, which can introduce factorization errors and degrade generation quality~\citep{FlexibilityTrap,li2026breaking}.%

{Classical latent-variable models address such dependence by introducing hidden variables, followed by inference or marginalization over the latent variables \cite{dempster1977maximum,rabiner1989tutorial}, often at substantial computational cost. Our paper aims to address such dependence in the tokenization representation space to avoid extra inference latency. The core research question in our work is, \emph{whether there exist tokens that, when decoded early, reduce the conditional dependence among the remaining unresolved positions and therefore reduce decoding latency.}  We refer to tokens that provide useful information for other unresolved positions as \emph{supporting tokens}.}

{Standard DLM decoding selects early tokens mainly from the model's current confidence scores. However, confidence only reflects the current prediction and does not capture which tokens are generally informative for the task \citep{FlexibilityTrap,fouriersampler,ayoub2026supportive}. Such decoding rules lack an explicit mechanism for identifying and prioritizing supporting tokens. %
We hypothesize that tokens consistently assigned high probability across related queries capture recurring task-specific patterns and can help resolve dependencies among masked positions.
Once revealed, such tokens can constrain the plausible values of other unresolved positions. Formally, we define the Dirichlet vocabulary prior to represent this task-level vocabulary support as follows.}

\paragraph{Dirichlet vocabulary prior.}
Let $\boldsymbol{\vartheta} \in \Delta^{V-1}$
denote a categorical distribution over the vocabulary, where
$\vartheta_v$ denotes the probability assigned to token $v$ within a
related group of queries. We place a Dirichlet prior on $\boldsymbol{\vartheta}$,
\begin{equation}
\boldsymbol{\vartheta}
\sim
\mathrm{Dir}(\boldsymbol{\alpha}),
\label{eq:dirichlet_prior}
\end{equation}
where $\boldsymbol{\alpha}=(\alpha_1,\ldots,\alpha_V)$ is the positive
parameter vector of the Dirichlet distribution, and $\alpha_v$
represents prior support for vocabulary item $v$.
As the conjugate prior to the categorical likelihood, the Dirichlet
distribution incorporates token evidence through closed-form additive
updates. Observing token counts $\mathbf{c}$ updates the parameters
from $\boldsymbol{\alpha}$ to $\boldsymbol{\alpha}+\mathbf{c}$.
Thus, $\alpha_v$ acts as a prior pseudo-count for token $v$, without
necessarily corresponding to an integer number of observations.
Further derivations of Dirichlet conjugacy and the posterior
predictive distribution are provided in
Appx.~\ref{sec:dirichlet_derivation}.

{Under an idealized Bayesian latent-variable model, we show that incorporating prior support into model confidence can reduce expected residual dependence under a fixed reveal budget (Appx.~\ref{sec:proof-dependency}). The theoretical analysis motivates our hypothesis in the next section that highly probable task-related tokens can serve as prior support and help resolve conditional dependencies.} %

\subsection{Answer-Free Dirichlet Prior Bank}
\label{sec:m2}

\begin{figure}[t]
    \centering
    \includegraphics[width=0.9\linewidth]{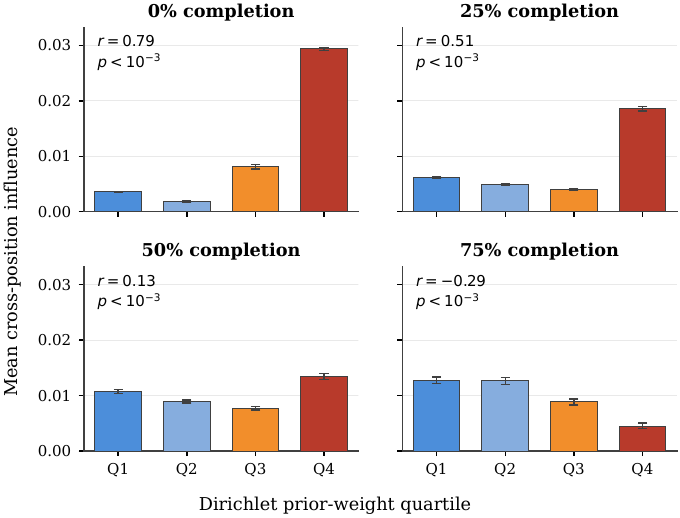}
    \vspace{-0.4cm}
    \caption{Prior weight and confidence gains
    on MATH-500 (generation length 128, block length 32).
    Q1--Q4 indicate increasing prior-weight quartiles.
    Bars show means with std errors; $r$ denotes
    Pearson correlation.}
    \label{fig:prior_influence}
    \vspace{-0.5cm}
\end{figure}

The Bayesian formulation above leaves one practical question: \emph{how to estimate an informative vocabulary prior for a test query without access to its answer}. {We propose to address this by constructing a \emph{Dirichlet Prior Bank} from an external corpus of answer-free queries based on aggregated vocabulary-level predictions in model generations. The connection between high-frequency tokens and their informativeness for resolving conditional dependencies is demonstrated in our empirical results, e.g., Fig.~\ref{fig:prior_influence} and \ref{fig:dep_kl_block32_main}.}

\paragraph{Prior construction.}
Let $\mathrm{D}_{u}=\{q_m\}_{m=1}^{M}$ denote the answer-free corpus. A query $q_m$ is represented by averaging its input token embeddings from the DLM, denoted as $E(q_m)$. The resulting embeddings are grouped into $K$ clusters using unsupervised $k$-means clustering, where $c_m\in\{1,\ldots,K\}$ denotes the cluster assignment of $q_m$ and $\boldsymbol{\mu}_k$ the centroid of cluster $k$.

The vocabulary prior for each cluster is estimated from the DLM's initial predictions on the queries assigned to that cluster. For each query $q_m$, a masked answer region is appended and the DLM is evaluated once at the fully masked state. For each masked position $i\in\mathrm{A}_m$ at the $0$-th step, the model produces \begin{equation}
p^{(m)}_{0,i}(v)
=
p_\theta
\left(
X_i=v
\mid
q_m
\right).
\label{eq:offline_prediction}
\end{equation}
Rather than using later denoising states, which are increasingly influenced by previously revealed answer tokens, we construct the prior from the fully masked step-$0$ predictions. At this stage, repeated predictive mass across answer positions provides an answer-free, query-conditioned signal that is aggregated into a coarse task-related vocabulary profile. Alternative prior construction strategies are demonstrated to be less promising than DPB in Appx.~\ref{alternative}.

Within cluster $k$, these step-$0$ predictions are aggregated into vocabulary-level soft counts $a_{k,v}$. With smoothing constant $\delta>0$, the Dirichlet parameters are defined as $\alpha_{k,v}=a_{k,v}+\delta$. Normalizing these parameters gives the cluster-level vocabulary prior,
\begin{equation}
a_{k,v}
=
\sum_{m:c_m=k}
\sum_{i\in\mathrm{A}_m}
p^{(m)}_{0,i}(v), \;\;  \pi_{k,v}
=
\frac{\alpha_{k,v}}
{\sum_{u=1}^{V}\alpha_{k,u}}.
\label{eq:offline_soft_counts}
\end{equation}

Each prior-bank entry therefore stores a cluster centroid together with a vocabulary prior estimated entirely from answer-free queries.

\paragraph{Prior retrieval.}
For a test query $q$, its embedding $E(q)$ is matched to the nearest cluster centroid, $k(q)=\arg\min_k \|E(q)-\boldsymbol{\mu}_k\|$, using Euclidean distance. No additional embedding normalization is applied during retrieval. The corresponding prior $\boldsymbol{\pi}_{k(q)}$ is retrieved as $\boldsymbol{\pi}_0$. Retrieval requires only a query embedding and a nearest-centroid lookup in a small prior-bank containing at most a few dozen clusters.

\emph{Does the retrieved vocabulary prior help identify supporting tokens?} To examine this question, we measure how revealing an individual candidate token affects confidence at other remaining masked positions. The analysis in Sec.~\ref{sec:mechanistic} (Fig.~\ref{fig:prior_influence}) shows that higher-prior tokens tend to yield greater confidence gains early in denoising, while this association weakens at later stages. These findings support using the retrieved prior to identify candidate supporting tokens when little answer context is available. The next subsection describes how this task-level signal is combined with current DLM evidence to guide token commitment.

\subsection{Prior-Guided Diffusion Decoding}
\label{sec:m3}

At decoding time, the retrieved prior provides task-level vocabulary support, while $\mathbf{p}_{t,i}$ provides instance-specific evidence from the current partially denoised sequence, where we leave the $q$ for simplicity. We combine these sources through a Dirichlet posterior update and use the posterior predictive probabilities to determine reveal order under a fixed schedule, while the same formulation also supports adaptive decoding.

\paragraph{Time-dependent prior.}
As more answer tokens are revealed, the current sequence provides increasingly specific context for the DLM. We therefore gradually remove the task-specific vocabulary bias of the retrieved prior by annealing it toward the uniform distribution over the decoding trajectory. Let $T$ denote the maximum decoding-step budget, and define $\rho_t=1-t/T$ for $0\leq t\leq T$. The prior weight for token $v$ at step $t$ is\begin{equation}
\pi_{t,v}=\rho_t\pi_{0,v}+(1-\rho_t)\frac{1}{V},
\label{eq:decayed_prior}
\end{equation}
This keeps $\sum_v\pi_{t,v}=1$ while flattening the prior over time. %

\paragraph{Dirichlet posterior update.}
Given the time-dependent prior, the current DLM prediction provides instance-specific evidence for each masked position. For position $i$, the probability vector $\mathbf{p}_{t,i}$ is treated as fractional categorical evidence with total mass $\lambda>0$. This gives the Dirichlet posterior
\begin{equation}
\boldsymbol{\vartheta}_{t,i}
\mid
\mathbf{p}_{t,i},\boldsymbol{\pi}_t
\sim
\mathrm{Dir}
\left(
\boldsymbol{\pi}_t
+
\lambda\mathbf{p}_{t,i}
\right).
\label{eq:dirichlet_posterior}
\end{equation}
Since both
$\boldsymbol{\pi}_t$ and $\mathbf{p}_{t,i}$ are normalized distributions, the total posterior concentration is $1+\lambda$. Taking the mean of the Dirichlet posterior gives the posterior predictive probability
\begin{equation}
\widetilde p_{t,i}(v)
=
\frac{
\pi_{t,v}
+
\lambda p_{t,i}(v)
}{
1+\lambda
}.
\label{eq:bayes_predictive}
\end{equation}
Here, $\lambda$ controls the relative strength of the current DLM evidence, with larger values placing more weight on the model prediction and smaller values giving greater relative influence to the retrieved prior. {{The Bayesian formulation provides a principled way to incorporate the prior into the decoding process, while the simplicity of Eq.~\ref{eq:bayes_predictive} taking the form of linear interpolation stems from the conjugacy between Dirichlet and categorical distributions that preserves the Dirichlet form of the posterior.}}%
\paragraph{Decoding strategies.}
By default, we use \emph{fixed-step decoding} with a predefined reveal budget at each step. For each eligible masked position $i$, we evaluate the posterior predictive probability in Eq.~\ref{eq:bayes_predictive} at the original DLM prediction $\hat v_{t,i}$ defined in Eq.~\ref{eq:dlm_top1}. Positions are then ranked by $\widetilde p_{t,i}(\hat v_{t,i})$, and the highest-ranked positions are selected according to the scheduled budget. Thus, the posterior predictive distribution is used only as a commitment-confidence score for the DLM's top-1 token, rather than as a replacement token distribution. {This ranking is equivalent to the prior-guided selection rule derived in Appx.~\ref{sec:proof-dependency}.}

We additionally support \emph{adaptive decoding}, where the number of positions revealed at each step is determined by applying a threshold to their posterior predictive confidence. For an original confidence threshold $\tau$, we use uniform prior support as the reference to obtain the corresponding posterior threshold
\begin{equation}
\widetilde{\tau}
=
\frac{1/V+\lambda\tau}{1+\lambda}
\approx
\frac{\lambda}{1+\lambda} \tau,
\label{eq:posterior_threshold}
\end{equation}

\begin{figure}
    \centering
    \includegraphics[width=0.7\linewidth]
    {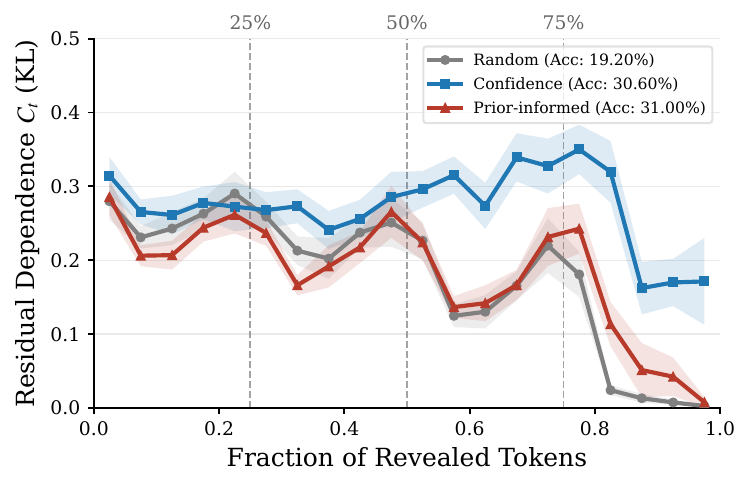}
    \vspace{-0.3em}
    \caption{
    Residual conditional dependence on MATH-500 with generation length $128$ and block length $32$. Shaded regions denote standard errors.}
    \label{fig:dep_kl_block32_main}
\vspace{-1.5em}
\end{figure}
where $1/V$ is negligible for a large vocabulary. Positions whose posterior predictive confidence exceeds $\widetilde{\tau}$ are committed. If none crosses the threshold, the scheduled reveal budget is followed using the same confidence for ranking. Thus, the same prior-guided confidence is used for ranking in fixed-step decoding and for both thresholding and ranking in adaptive decoding.

\emph{Does prior-guided reveal ordering reduce conditional dependence among the remaining masked positions?} Analysis in Sec.~\ref{sec:mechanistic} (Fig.~\ref{fig:dep_kl_block32_main}) shows that, under matched reveal budgets, prior-guided decoding generally yields lower average residual dependence than confidence-based decoding, as measured by Eq.~\ref{eq:conditional_dependence}. This finding supports the view that prioritising candidate supporting tokens provides context that makes the remaining predictions less sensitive to individual token revelations.

\vspace{-0.3cm}
\section{Experiments}
\vspace{-0.3cm}

We evaluate \method{} across multiple tasks and decoding settings in terms of generation
quality and efficiency, and further study the effect of different prior choices.
\vspace{-0.1cm}
\subsection{Experimental Setup}

We evaluate our method on five benchmarks across three reasoning categories: GSM8K~\citep{GSM8K} and MATH-500~\citep{math500} for math, HumanEval~\citep{HumanEval} and MBPP~\citep{mbpp} for code generation, and Countdown~\citep{d1} for symbolic planning. 

We use LLaDA-8B-Instruct~\citep{llada8b} as the main backbone and evaluate under both fixed-step and adaptive decoding (committing tokens with confidence above $\tau=0.95$), as well as Fast-dLLM~\citep{fastdllm} to verify compatibility with KV-cached parallel decoding. Unless otherwise noted, we set the block size to $32$ and the number of clusters to $K=8$, keeping all decoding settings identical between each baseline and its prior-guided counterpart. We report task-specific quality metrics alongside decoding steps and speed-up. Full details on evaluation protocols, prior construction, hyperparameter selection, and overhead are in Appx.~\ref{sec:implementation_details}.

\vspace{-0.1cm}
\subsection{Main Results and Analysis}
\label{sec:main_results}

\begin{table*}[t]
\centering
\vspace{-0.4cm}
\caption{Task performance and decoding efficiency of LLaDA-8B-Instruct under
fixed-step and adaptive decoding. Each cell reports performance and average
decoding steps in \textcolor{stepblue}{blue}, with speedup relative to the
corresponding maximum-step budget shown in \textcolor{speedorange}{orange
parentheses}. Bold indicates the best performance within each setting, shaded
cells denote our \textcolor{ForestGreen}{\method{}}, and ``--'' denotes configurations that terminated with
a runtime crash under Fast-dLLM. %
}
\label{tab:main_exp}
\vspace{-0.2cm}
\small
\setlength{\tabcolsep}{10pt}
\renewcommand{\arraystretch}{0.9}
\resizebox{0.85\linewidth}{!}{
\begin{tabular}{@{}lc|cc|cccc@{}}

\toprule

\multirow{2}{*}{Benchmark}
& \multirow{2}{*}{\makecell{Max.\\Steps}}
& \multicolumn{2}{c}{Fixed-step decoding}
& \multicolumn{4}{c}{Adaptive decoding} \\

\cmidrule(lr){3-4}
\cmidrule(lr){5-8}

& & LLaDA
& \makecell{LLaDA\\+ \color{ForestGreen}\method{}}
& LLaDA
& \makecell{LLaDA\\+ \color{ForestGreen}\method{}}
& Fast-dLLM
& \makecell{Fast-dLLM\\+ \color{ForestGreen}\method{}} \\

\midrule

\multirow{3}{*}{HumanEval}
& 128
& \resultcell{26.22}{128.0}{1.0}
& \ourscell{\textbf{32.32}}{128.0}{1.0}
& \resultcell{26.22}{60.0}{2.1}
& \ourscell{\textbf{29.27}}{\enspace47.5}{2.7}
& \resultcell{\textbf{28.05}}{49.9}{2.6}
& \ourscell{27.44}{\enspace45.6}{2.8} \\

& 256
& \resultcell{38.41}{256.0}{1.0}
& \ourscell{\textbf{39.63}}{256.0}{1.0}
& \resultcell{37.80}{121.3}{2.1}
& \ourscell{\textbf{39.02}}{108.1}{2.4}
& \resultcell{35.34}{103.2}{2.5}
& \ourscell{\textbf{36.59}}{\enspace91.1}{2.8} \\

\midrule

\multirow{3}{*}{GSM8K}
& 128
& \resultcell{69.98}{128.0}{1.0}
& \ourscell{\textbf{71.11}}{128.0}{1.0}
& \resultcell{69.83}{60.8}{2.1}
& \ourscell{\textbf{70.13}}{\enspace55.7}{2.3}
& \resultcell{69.45}{65.3}{2.0}
& \ourscell{\textbf{69.67}}{\enspace58.8}{2.2} \\

& 256
& \resultcell{\textbf{75.06}}{256.0}{1.0}
& \ourscell{74.08}{256.0}{1.0}
& \resultcell{\textbf{74.60}}{89.7}{2.9}
& \ourscell{\textbf{74.60}}{\enspace81.7}{3.1}
& \resultcell{71.27}{97.9}{2.6}
& \ourscell{\textbf{72.71}}{\enspace84.5}{3.0} \\

\midrule

\multirow{3}{*}{MBPP}
& 128
& \resultcell{\textbf{37.80}}{128.0}{1.0}
& \ourscell{37.20}{128.0}{1.0}
& \resultcell{\textbf{37.40}}{45.4}{2.8}
& \ourscell{37.20}{\enspace43.5}{2.9}
& \resultcell{37.80}{44.4}{2.9}
& \ourscell{\textbf{39.80}}{\enspace47.5}{2.7} \\

& 256
& \resultcell{36.00}{256.0}{1.0}
& \ourscell{\textbf{36.20}}{256.0}{1.0}
& \resultcell{36.00}{51.2}{5.0}
& \ourscell{\textbf{38.20}}{\enspace43.8}{5.8}
& \resultcell{25.80}{80.1}{3.2}
& \ourscell{\textbf{26.00}}{\enspace86.1}{3.0} \\

\midrule

\multirow{3}{*}{MATH-500}
& 128
& \resultcell{30.80}{128.0}{1.0}
& \ourscell{\textbf{31.40}}{128.0}{1.0}
& \resultcell{30.60}{74.1}{1.7}
& \ourscell{\textbf{31.00}}{\enspace69.9}{1.8}
& \resultcell{27.20}{77.9}{1.6}
& \ourscell{\textbf{27.80}}{\enspace75.5}{1.7} \\

& 256
& \resultcell{31.20}{256.0}{1.0}
& \ourscell{\textbf{32.80}}{256.0}{1.0}
& \resultcell{\textbf{32.00}}{122.1}{2.1}
& \ourscell{31.40}{115.6}{2.2}
& \resultcell{27.40}{131.5}{1.9}
& \ourscell{\textbf{29.60}}{122.3}{2.1} \\
\midrule

\multirow{5}{*}{Countdown}
& 64
& \resultcell{37.89}{64.0}{1.0}
& \ourscell{\textbf{41.41}}{\enspace64.0}{1.0}
& \resultcell{39.84}{41.1}{1.6}
& \ourscell{\textbf{40.62}}{\enspace34.6}{1.8}
& --  
& \cellcolor{oursbg}{--} \\

& 128
& \resultcell{22.27}{128.0}{1.0}
& \ourscell{\textbf{23.05}}{128.0}{1.0}
& \resultcell{20.31}{90.5}{1.4}
& \ourscell{\textbf{23.44}}{\enspace89.5}{1.4}
& \resultcell{23.05}{92.6}{1.4}
& \ourscell{\textbf{24.61}}{\enspace85.1}{1.5} \\

& 256
& \resultcell{16.80}{256.0}{1.0}
& \ourscell{\textbf{20.31}}{256.0}{1.0}
& \resultcell{16.80}{182.3}{1.4}
& \ourscell{\textbf{17.58}}{177.6}{1.4}
& \resultcell{20.31}{193.1}{1.3}
& \ourscell{\textbf{20.70}}{175.8}{1.5} \\

\bottomrule
\end{tabular}}
\vspace{-0.4cm}
\end{table*}

\paragraph{Overall performance and efficiency.}
Tab.~\ref{tab:main_exp} shows that \method{} generally
improves fixed-step decoding, with particularly clear
gains on HumanEval and Countdown. %
Across 32 matched comparisons, \method{} improves generation quality in 26, with an average gain of 1.17\%. Under adaptive decoding, \method{} reduces the average number of decoding steps in 19 of 21 comparisons and improves both quality and efficiency in 15.
A two-sided sign test that yields $p=1.9\times10^{-4}$ confirms the consistent direction of the gain. Note the test is interpreted descriptively given the heterogeneous evaluation settings.

Under adaptive LLaDA decoding ($\tau=0.95$),
\method{} generally maintains or improves performance
while reducing decoding steps. On HumanEval with a
128-step budget, Pass@1 increases from 26.22 to 29.27
while the average step count decreases from 60.0 to 47.5. 
Applying \method{} to Fast-dLLM further demonstrates
its promising compatibility with existing acceleration methods.%

The gains vary across tasks, potentially reflecting their
suitability for parallel denoising~\citep{ye2025autoregressiondiscretediffusioncomplex}.
Tasks like Countdown impose global constraints across
positions, making informative reveal orders particularly
valuable. These gains require only a $K$-way centroid
lookup per query and a lightweight confidence update,
without additional DLM forward passes.
\begin{figure}
    \centering
    \begin{subfigure}[t]{0.48\linewidth}
        \centering
        \includegraphics[width=\linewidth]
{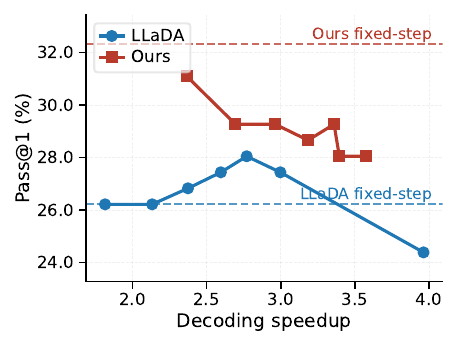}
        \label{fig:quality_efficiency_humaneval}
    \end{subfigure}
    \hfill
    \begin{subfigure}[t]{0.48\linewidth}
        \centering
        \includegraphics[width=\linewidth]
        {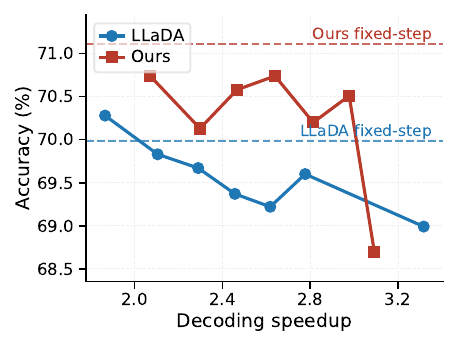}
        \label{fig:quality_efficiency_gsm8k}
    \end{subfigure}
    \vspace{-2em}
    \caption{Quality--efficiency trade-off under different commitment
    thresholds. Dashed lines denote fixed-step decoding. \emph{Left:} HumanEval; \emph{Right:} GSM8K.}
    \label{fig:quality_efficiency}
    \vspace{-0.4cm}
\end{figure}
\paragraph{Quality--efficiency trade-off.}
Fig.~\ref{fig:quality_efficiency} compares decoding quality and efficiency at generation length $128$ across commitment thresholds $\tau \in \{0.975, 0.95, 0.925, 0.90, 0.875, 0.85, 0.80\}$. {Across 13 out of 14 settings, \method{} improves
generation quality, while generally reducing decoding steps on both benchmarks. At very low commitment thresholds, overly aggressive parallel decoding can degrade baseline performance. Since \method{} relies on early supporting tokens to guide later predictions, its effectiveness may also be limited in this regime.} Full numerical results, including the corresponding decoding steps for each threshold, are reported in Appx.~\ref{sec:quality_efficiency_full}.

\vspace{-0.1cm}
\subsection{Compatibility with Other Methods}
\label{sec:compatibility_main}
\method{} is plugged into recent DLM decoding methods Prophet~\citep{Prophet} and AHD~\citep{AHD} to test its effectiveness. Prophet commits tokens based on the confidence margin between top two candidates, while AHD uses anchor tokens and historical prediction stability to unlock tokens beyond the current block boundary. Tab.~\ref{tab:compat_other_decoders} reports each method and its \method{} version. Note that Prophet and AHD use their original
implementations. Following AHD's original
setting, both AHD variants use $\tau=0.90$ instead
of the default $\tau=0.95$.

The results show that \method{} improves Prophet on HumanEval across the reported generation settings and improves GSM8K in one setting. With AHD, \method{} matches or improves the reported scores in all settings and reduces the average number of decoding steps. The smaller accuracy gains with AHD may be because AHD already uses anchor tokens and historical stability to make aggressive commitment decisions, leaving less room for an additional confidence prior to change the token order. Overall, these results suggest that \method{} is largely orthogonal to existing commitment rules.

\vspace{-0.1cm}
\subsection{What Makes a Useful Prior?}
We study how prior relevance affects performance, whether localized priors provide an advantage over a single global prior, and how sensitive the method is to the prior-bank structure.

\begin{table}[t]
\centering
\vspace{-0.3cm}
\caption{\method{} as a plug-in for existing decoding methods.
\emph{Top:} Prophet; \emph{Bottom:} AHD.}
\label{tab:compat_other_decoders}
\vspace{-0.3cm}
\scriptsize
\setlength{\tabcolsep}{3.0pt}
\renewcommand{\arraystretch}{0.9}

\begin{subtable}{\linewidth}
\centering
\resizebox{0.85\linewidth}{!}{
\begin{tabular}{@{}llcc@{}}
\toprule
Benchmark & Len. & Prophet
& Prophet+\color{ForestGreen}{\method{}} \\
\midrule

\multirow{2}{*}{HumanEval}
& 128
& \resultcell{24.39}{81.30}{1.57}
& \ourscell{\textbf{31.10}}{\enspace84.41}{1.52} \\
& 256
& \resultcell{37.80}{177.76}{1.44}
& \ourscell{\textbf{40.24}}{176.65}{1.45} \\

\addlinespace[2pt]
\multirow{2}{*}{GSM8K}
& 128
& \resultcell{52.01}{96.09}{1.33}
& \ourscell{\textbf{64.06}}{110.71}{1.16} \\
& 256
& \resultcell{\textbf{69.67}}{202.68}{1.26}
& \ourscell{69.07}{202.61}{1.26} \\

\bottomrule
\end{tabular}
}
\phantomsubcaption
\label{tab:compat_prophet}
\end{subtable}

\par\medskip

\begin{subtable}{\linewidth}
\centering
\resizebox{0.85\linewidth}{!}{
\begin{tabular}{@{}llcc@{}}
\toprule
Benchmark & Len. & AHD
& AHD+\color{ForestGreen}{\method{}} \\
\midrule

\multirow{2}{*}{HumanEval}
& 128
& \resultcell{27.44}{34.82}{3.68}
& \ourscell{\textbf{28.05}}{\enspace33.35}{3.84} \\
& 256
& \resultcell{36.59}{90.91}{2.82}
& \ourscell{\textbf{37.80}}{\enspace73.16}{3.50} \\

\addlinespace[2pt]
\multirow{2}{*}{MATH-500}
& 128
& \resultcell{23.20}{57.87}{2.21}
& \ourscell{\textbf{23.60}}{\enspace52.65}{2.43} \\
& 256
& \resultcell{31.00}{105.54}{2.43}
& \ourscell{\textbf{31.20}}{102.19}{2.51} \\

\bottomrule
\end{tabular}
}
\phantomsubcaption
\label{tab:compat_ahd}
\end{subtable}

\par\smallskip

\end{table}
\paragraph{Does prior source matter?}
To isolate the effect of prior information, we compare
Dirichlet priors constructed from different question
sources under the same decoding rule.
Tab.~\ref{tab:prior_source_ablation} shows that
task-related priors generally yield larger gains than
the general-domain SQuAD~\citep{squad} prior or unrelated priors.
{HumanEval achieves the highest performance with a relevant Python coding prior \texttt{mbpp\_c8} as expected.}
Combining the GSM8K and MBPP
prior banks ($K=16$) yields the best GSM8K accuracy
(71.34) while improving HumanEval and MATH-500 over
the no-prior baseline.
{This suggests that nearest-centroid retrieval mitigates the potential negative effects of
less relevant priors by selectively retrieving
task-related priors from a heterogeneous prior bank.}

\begin{table}[t]
\centering
\vspace{-0.4cm}
\caption{Effect of prior source on downstream performance.
Parentheses show changes from the no-prior baseline.
\textbf{Bold} and \underline{underlined} values denote
the best and second-best results.}
\label{tab:prior_source_ablation}
\scriptsize
\vspace{-0.2cm}
\resizebox{\columnwidth}{!}{
\begin{tabular}{@{}lccc@{}}
\toprule
Prior Source
& HumanEval
& GSM8K
& MATH-500 \\
\midrule

No prior
& {26.22}
& 69.98
& 30.80 \\

\texttt{pycode\_c8}
& 27.44 {\tiny $({+1.22})$}
& 67.93 {\tiny $(-2.05)$}
& 30.80 {\tiny $(0.00)$} \\

\texttt{mbpp\_c8}
& \textbf{32.32} {\tiny $({+6.10})$}
& 69.67 {\tiny $(-0.31)$}
& 31.40 {\tiny $(+0.60)$} \\

\texttt{squad\_c8}
& 26.22 {\tiny $({0.00})$}
& 67.10 {\tiny $(-2.88)$}
& 30.80 {\tiny $(0.00)$} \\

\texttt{gsm8k\_c8}
& \underline{28.05} {\tiny $({+1.83})$}
& \underline{71.11} {\tiny $(+1.13)$}
& 31.40 {\tiny $(+0.60)$} \\

\texttt{math\_hard\_c8}
& 24.39 {\tiny $({-1.83})$}
& 69.75 {\tiny $(-0.23)$}
& \textbf{32.80} {\tiny $(+2.00)$} \\

\texttt{gsm8k\_mbpp\_c16}
& \underline{28.05} {\tiny $({+1.83})$}
& \textbf{71.34} {\tiny $(+1.36)$}
& \underline{31.80} {\tiny $(+1.00)$} \\

\bottomrule
\end{tabular}
}
\vspace{-0.5cm}
\end{table}

\paragraph{Does prior proximity predict utility?}
Closer priors generally yield better performance, supporting our nearest-centroid retrieval strategy. Detailed results are reported in Appx.~\ref{sec:prior_proximity}.
\paragraph{Sensitivity to prior-bank size.}
{Performance is generally stable across the tested
cluster counts $K$, suggesting that the effectiveness of \method{} does not
rely on a sophisticated partition of the query space, while a large $K$ may leave insufficient data
within each cluster for reliable prior estimation.}
We use $K=8$ to balance performance and prior-bank size.
Detailed results are reported in Appx.~\ref{sec:prior_bank_size}.

\vspace{-0.1cm}
\subsection{Analysis of Denoising Dynamics}
\label{sec:mechanistic}
\paragraph{Prior weight and token influence.}
At different denoising stages, we group masked positions
into quartiles by the prior weight of their top-1 predictions.
We reveal each predicted token individually and measure the
mean change in top-1 confidence at the remaining masked
positions. On MATH-500, Fig.~\ref{fig:prior_influence} shows
that higher-prior tokens tend to induce larger confidence
gains early in decoding, with the highest quartile yielding
the largest gains at $0\%$ and $25\%$ progress. This suggests
that task-level priors are particularly informative before
sufficient context becomes available. {Additional results in
Fig.~\ref{fig:prior_influence_additional}
show that this association can vary across tasks
and denoising stages.}
\paragraph{Residual conditional dependence.}
We then examine whether prior-guided reveal ordering reduces the conditional dependence defined in Eq.~\ref{eq:conditional_dependence}. We average $C_{j\rightarrow k}(W_t)$ over sampled masked pairs $j$ and $k$ to obtain the trajectory-level residual dependence score $C_t$ at step $t$. Three reveal schedules are compared under the same model and reveal budget. \textsc{Random} selects masked positions uniformly at random. \textsc{Confidence} ranks positions using the original DLM confidence, while \textsc{Prior-informed} ranks them using the confidence after incorporating the retrieved prior. Fig.~\ref{fig:dep_kl_block32_main} shows that, under the default block size used in the main experiments, the prior-informed schedule generally leaves lower residual dependence than Confidence-only decoding. The relation, $C_t^{\mathrm{Prior}} < C_t^{\mathrm{Confidence}}$, holds
over substantial portions of the denoising trajectory.
Together with Fig.~\ref{fig:prior_influence}, these results provide two complementary observations. High-prior tokens tend to have greater influence during early denoising, while prior-guided reveal ordering leaves lower residual dependence among the remaining masked positions. The non-monotonic pattern mainly reflects block-boundary effects under block-wise decoding (See Appx.~\ref{sec:additional_dependency}). %

\vspace{-0.34cm}
\section{Conclusion}
\vspace{-0.35cm}
We propose \method{}, a training-free decoding framework for masked diffusion language models that uses an answer-free, query-conditioned vocabulary prior to guide token reveal order. Across reasoning, code generation, and planning tasks, \method{} generally improves generation quality and decoding efficiency and remains compatible with existing acceleration methods. Empirical analysis further shows that higher-prior tokens tend to have greater influence during early denoising, while prior-guided ordering generally reduces residual conditional dependence among unresolved positions. %

\section*{Limitations}
{
The effectiveness of \method{} depends on the relevance of the retrieved prior to the target query, as less relevant priors may introduce undesirable vocabulary biases. Our theoretical analysis relies on an idealised Bayesian latent-variable model and provides motivation for prior-guided decoding rather than an optimality guarantee for the practical decoding rule. The theorem assumes a common background distribution, exact model marginals and a retrieved prior equal to the latent mean, and its fixed-budget comparison averages over possible token values. Future work will explore more adaptive prior construction and retrieval, including dynamic prior updates during denoising and finer-grained query matching, and also reduce the gap between theoretical analyses and the method in practice. 
}

\section*{AI Use Statement}
ChatGPT (GPT-5.6 Sol and Astra) has been used for paraphrasing and improving manuscript clarity, as well as assisting with verification of the mathematical proof in Sec.~\ref{sec:proof-dependency}. All AI-assisted content was reviewed and revised by the authors, who take full responsibility for the final manuscript.

\bibliography{custom}
\newpage
\appendix
\section{Mathematical Details}

\newcommand{\TC}{\operatorname{TC}}
\newcommand{\Dir}{\operatorname{Dir}}
\newcommand{\Cat}{\operatorname{Cat}}
\newcommand{\Bern}{\operatorname{Bern}}
\newcommand{\ind}{\mathbf{1}}
\subsection{Dirichlet Conjugacy and Posterior Predictive Distribution}
\label{sec:dirichlet_derivation}

Our vocabulary prior is based on the conjugacy between the Dirichlet distribution and categorical token observations. This choice is especially convenient in diffusion language models, where each unresolved position is repeatedly represented by a categorical distribution over the vocabulary during denoising. Let
\begin{equation}
\boldsymbol{\vartheta}
=
(\vartheta_1,\ldots,\vartheta_{|\mathrm V|}),
\qquad
\sum_{v=1}^{|\mathrm V|}\vartheta_v=1,
\end{equation}
denote the latent vocabulary distribution associated with a group of related
queries. We assume
\begin{equation}
p(\boldsymbol{\vartheta})
=
\mathrm{Dir}(\boldsymbol{\vartheta};\boldsymbol{\alpha})
\propto
\prod_{v=1}^{|\mathrm V|}
\vartheta_v^{\alpha_v-1}.
\end{equation}

Suppose the retrieved related examples provide token observations
$\mathcal D={z_1,\ldots,z_N}$, with vocabulary counts
\begin{equation}
c_v
=
\sum_{n=1}^{N}
\mathbf{1}[z_n=v].
\end{equation}
Under a categorical likelihood,
\begin{equation}
p(\mathcal D\mid\boldsymbol{\vartheta})
\propto
\prod_{v=1}^{|\mathrm V|}
\vartheta_v^{c_v}.
\end{equation}
Combining the likelihood with the Dirichlet prior yields
\begin{align}
p(\boldsymbol{\vartheta}\mid\mathcal D)
&\propto
p(\mathcal D\mid\boldsymbol{\vartheta})
p(\boldsymbol{\vartheta})\
&\propto
\prod_{v=1}^{|\mathrm V|}
\vartheta_v^{\alpha_v+c_v-1},
\end{align}
and therefore
\begin{equation}
\boldsymbol{\vartheta}\mid\mathcal D
\sim
\mathrm{Dir}(\boldsymbol{\alpha}+\mathbf c).
\label{eq:dirichlet_posterior_v2}
\end{equation}

Hence, incorporating additional evidence amounts to an additive pseudo-count
update,
\begin{equation}
\alpha_v \leftarrow \alpha_v+c_v,
\end{equation}
without requiring iterative Bayesian inference or optimization. The posterior
predictive probability of observing vocabulary item $v$ is available in closed
form:
\begin{equation} 
p(z_{\mathrm{new}}=v\mid\mathcal D) = \mathbb{E}[\vartheta_v\mid\mathcal D] = \frac{\alpha_v+c_v} {\sum_{u=1}^{|\mathrm V|}(\alpha_u+c_u)}. 
\label{eq:posterior_predictive} 
\end{equation}

This conjugate structure is useful for diffusion decoding for two reasons.
First, the model prediction at every unresolved position is itself categorical,
so the Bayesian support signal has the same vocabulary-level representation as
the DLM output. Second, because diffusion decoding repeatedly revisits
unresolved positions, the support statistics can be reused or updated across
denoising steps through closed-form count updates rather than through an
additional learned estimator.

In our decoding rule, we use only the normalized posterior support
\begin{equation}
\pi(v) = \frac{\alpha_v} {\alpha_0}, \qquad \alpha_0=\sum_{u=1}^{|\mathrm V|}\alpha_u. 
\end{equation}
as an auxiliary signal for determining which positions to reveal. In
particular, $\pi(v)$ affects the reveal policy but does not modify the DLM
distribution $p_\theta(x_i\mid x_t)$. This separation allows the vocabulary
prior to inject task-related supporting information while preserving the
pretrained generative distribution of the diffusion language model.

\subsection{Frequency-informed decoding with soft support}
\label{sec:proof-dependency}
\paragraph{Model.}

Fix the decoding context $c$ for a generation and suppress it throughout. Let $U$ denote the set of currently masked positions, with $n=|U|$, and let the vocabulary $\mathcal{V}$ have size $V=|\mathcal{V}|\geq2$. Let $\boldsymbol{\pi}=(\pi_v)_{v\in\mathcal V}$ be the vocabulary
profile with $\pi_v=\alpha_v/\sum_{u\in\mathcal V}\alpha_u$ and
$\alpha_v>0$ for every $v$. All positions share the same background
distribution $b=(b_v)_{v\in\mathcal V}$, where $b_v=b(v\mid c)>0$
and $\sum_{v\in\mathcal V}b_v=1$. A single latent vocabulary
distribution $Z$ couples the masked positions. We assume
\begin{equation}
\begin{aligned}
 &Z\sim\Dir(\kappa\boldsymbol{\pi}),\\
 &X_i\mid Z\overset{\mathrm{ind}}{\sim}
 \Cat\big(a_iZ+(1-a_i)b\big),
\end{aligned}
\label{eq:soft-model}
\end{equation}
where $\kappa>0$ controls the concentration of $Z$ about its
mean $\mathbb E[Z\mid c]=\boldsymbol{\pi}$ and $a_i\in[0,1]$
measures how strongly position $i$ depends on $Z$. The positions
are independent given $Z$ and can become dependent when we
marginalise over $Z$.

Equivalently, draw $A_i\sim\operatorname{Bernoulli}(a_i)$ independently across positions and independently of $Z$:
position $i$ samples from $Z$ when $A_i=1$ and from $b$ otherwise.
For $0<a_i<1$, every word can arise through either source, and several positions can
sample different words from $Z$. Bayes' rule gives
\begin{equation}
 \Pr(A_i=1\mid X_i=v)
 =\frac{a_i\pi_v}{a_i\pi_v+(1-a_i)b_v}.
 \label{eq:soft-support}
\end{equation}
For fixed $0<a_i<1$, this probability increases with the prior enrichment
$\pi_v/b_v$: a word recurrent in the task population relative to the
model background is more likely to originate from shared structure.

\paragraph{Objective.}
Let $p$ be the joint law in Eq.~\ref{eq:soft-model} at the
fixed context $c$. For any $S\subseteq U$ chosen before observing
the token values, write $R=U\setminus S$. We first sample $X_S$ jointly from $p$, then sample the remaining tokens independently from their exact conditional marginals, yielding
$Q_S(x_U)=p(x_S)\prod_{j\in R}p(x_j\mid x_S).$
The expected residual factorisation error is
\begin{equation}
\begin{aligned}
 &\mathcal E(S):=\mathbb E_{X_S}\Big[
 \KL\Big(p(X_R\mid X_S)\\
 &\qquad\Big\|\,
 \prod_{j\in R}p(X_j\mid X_S)\Big)\Big].
\end{aligned}
\label{eq:decoding-error}
\end{equation}
Equivalently,
$\mathcal E(S)=\KL(p\|Q_S)=\TC(X_R\mid X_S)$, the sum of conditional
marginal entropies minus conditional joint entropy, where TC means Total Correlation. Treating $X_\varnothing$ as constant gives
$\mathcal E(\varnothing)=\TC(X_U)$. If $|R|\leq 1$, the
factorisation is exact, so $\mathcal E(S)=0$.
In particular, $\mathcal E(U)=0$.

\begingroup
\begin{theorem}[Additive prior-guided selection]
\label{thm:soft-frequency}
Fix a decoding state at step $t$, an eligible set $B\subseteq U$ and
a reveal budget $1\leq m\leq |B|$ with $m<n$. Under
Eq.~\ref{eq:soft-model}, assume that the retrieved prior
$\boldsymbol{\pi}_0$ equals the latent mean
$\boldsymbol{\pi}$ and that the DLM
supplies the exact marginals
\begin{equation}
 p_i(v):=p_{t,i}(v)=(1-a_i)b_v+a_i\pi_v.
 \label{eq:soft-marginal}
\end{equation}
For each $i\in B$ and prior weight $\eta\geq 0$, define
\begin{equation}
\begin{aligned}
 \hat v_i &= \arg\max_{v\in\mathcal V}p_i(v),\\
 s_i(\eta) &= p_i(\hat v_i)+\eta\,\pi_{\hat v_i}.
\end{aligned}
\label{eq:frequency-position-score}
\end{equation}
Let $S_\eta$ contain the $m$ positions in $B$ with the highest scores.
Break token ties at every position using the same fixed total order
on $\mathcal V$. Break position ties using a fixed total order on
$B$. Neither order depends on $\eta$. For $0\leq\eta_1\leq\eta_2$,
\begin{equation}
 \mathcal E(S_{\eta_2})\leq\mathcal E(S_{\eta_1}).
 \label{eq:additive-monotonicity}
\end{equation}
The inequality is strict if $S_{\eta_1}\neq S_{\eta_2}$ and at least
one position $j\in U\setminus(S_{\eta_1}\cup S_{\eta_2})$ has $a_j>0$.
For fixed-step \textnormal{\method{}} with $\lambda>0$ and
$0\leq\rho_t\leq 1$, the comparison with confidence alone
uses $\eta_1=0$ and $\eta_2=\rho_t/\lambda$.
\end{theorem}

\begin{proof}
The decoder cannot see the coupling $a_i$. It sees only confidence and
the prior support $h_i=\pi_{\hat v_i}$ of the top-1 token. We show that
greater prior support implies stronger coupling, and that revealing more
strongly coupled positions leaves less error.

\emph{Step 1: \method{} uses the additive score.}
Substituting Eq.~\ref{eq:decayed_prior} into Eq.~\ref{eq:bayes_predictive}
at the top-1 token from Eq.~\ref{eq:dlm_top1} gives
\[
 \widetilde p_{t,i}(\hat v_i)
 =\frac{\lambda}{1+\lambda}\,s_i(\rho_t/\lambda)
  +\frac{1-\rho_t}{V(1+\lambda)}.
\]
The scale is positive and the offset is the same for all positions, so
\method{} selects $S_{\rho_t/\lambda}$ and confidence alone selects $S_0$.

\emph{Step 2: More prior support means stronger coupling.}
Let $r_a=(1-a)b+a\boldsymbol{\pi}$, so $p_i=r_{a_i}$. As $a$ grows, the
top-1 token can only move towards tokens with more prior support. To see
this, take $a_i>a_k$ and let $d(a)=r_a(\hat v_i)-r_a(\hat v_k)$. Each token
wins at its own position, so $d(a_k)\leq0\leq d(a_i)$. Since $d$ is affine,
it is non-decreasing, and $h_i-h_k=d(1)\geq d(a_i)\geq0$. If $a_i=a_k$, the
two marginals and top-1 tokens coincide, so $h_i=h_k$. Therefore
\[
 h_i>h_k\quad\Longrightarrow\quad a_i>a_k.
\]

\emph{Step 3: Revealing a position removes what it tells us about the
rest.}
Let $G$ be the revealed set, $i\notin G$ and $R=U\setminus(G\cup\{i\})$.
Expanding $\mathcal E$ into entropies and using
$H(X_i,X_R\mid X_G)=H(X_i\mid X_G)+H(X_R\mid X_G,X_i)$ gives
\[
 \mathcal E(G)-\mathcal E(G\cup\{i\})
 =\sum_{j\in R}I(X_i;X_j\mid X_G).
\]

\emph{Step 4: A weakly coupled position is a noisy copy of a strongly
coupled one.}
Let $a_i\geq a_k$ with $a_i>0$, and set $\gamma=a_k/a_i$. Copy $X_i$ with
probability $\gamma$ and otherwise redraw from $b$. Given $Z$, the copy has
distribution
\[
 \gamma\big[a_iZ+(1-a_i)b\big]+(1-\gamma)b=a_kZ+(1-a_k)b,
\]
the same as $X_k$. Since positions are independent given $Z$, the copy can
replace $X_k$ without changing its joint law with the other tokens. It
carries the information in $X_i$ when kept and none when redrawn, and
knowing which case occurred can only add information. Hence, for any other
hidden position $j$,
\begin{equation}
 I(X_k;X_j\mid X_G)\leq\gamma\,I(X_i;X_j\mid X_G).
 \label{eq:information-order}
\end{equation}
If $a_i=0$, both positions carry no information.

\emph{Step 5: Swapping in a more strongly coupled position cannot hurt.}
Apply Step~3 to $i$ and $k$ and subtract. What they tell us about each
other cancels, so by Step~4
\[
\begin{aligned}
 &\mathcal E(G\cup\{k\})-\mathcal E(G\cup\{i\})\\
 &\quad=\sum_{j\in U\setminus(G\cup\{i,k\})}
 \big[I(X_i;X_j\mid X_G)\\
 &\qquad\qquad-I(X_k;X_j\mid X_G)\big]\geq0.
\end{aligned}
\]

\emph{Step 6: A larger prior weight makes only such swaps.}
Suppose $i$ replaces $k$ when the weight rises from $\eta_1$ to $\eta_2$.
Then $s_i-s_k$, which has slope $h_i-h_k$ in $\eta$, goes from $\leq0$ to
$\geq0$, so $h_i\geq h_k$. Equality would mean a tie at both weights, which
the fixed position order would resolve the same way. Hence $h_i>h_k$, and
Step~2 gives $a_i>a_k$. Both sets have $m$ positions, so $S_{\eta_1}$ becomes
$S_{\eta_2}$ through one-for-one swaps. By Step~5, none increases the error,
which proves Eq.~\ref{eq:additive-monotonicity}.

\emph{Strict improvement.}
Let $j$ lie outside both sets with $a_j>0$. In every swap $a_i>a_k$, so
$\gamma<1$. Moreover, $X_i$ is informative about $X_j$, because
\[
\begin{aligned}
 &\operatorname{Cov}\big(\ind[X_i=v],\ind[X_j=v]\mid X_G=x_G\big)\\
 &\quad=a_ia_j\operatorname{Var}(Z_v\mid X_G=x_G)>0.
\end{aligned}
\]
The variance is positive because the Dirichlet density and the likelihood
of $x_G$ are positive throughout the interior of the simplex, so $x_G$
never determines $Z$. Thus Eq.~\ref{eq:information-order} makes the term for
$j$ in Step~5 strictly positive, and every swap strictly lowers the error.
\end{proof}

\paragraph{Implication.}
Theorem~\ref{thm:soft-frequency} proves that, under the model in
Eq.~\ref{eq:soft-model} and at the same decoding state and reveal budget,
adding prior support to confidence never increases the expected residual
dependence, and strictly reduces it when the prior changes the selected set
and a position with $a_j>0$ remains outside both sets. Fixed-step \method{}
ranks positions by exactly this score, with the DPB
supplying the prior support and $\rho_t/\lambda$ setting its weight, so any
position that the prior swaps in is more strongly coupled to the shared
structure than the one it replaces, which is the reason why \method{}
reveals supporting tokens first.
\par
\endgroup

\section{Implementation Details}
\label{sec:implementation_details}

This section provides additional details on the evaluation protocol, prior sources, construction and retrieval of the Dirichlet Prior Bank (DPB), hyperparameter selection, and computational overhead.

\paragraph{Evaluation protocol.}
All benchmarks are evaluated in the zero-shot setting except MBPP, which uses three-shot prompting to specify the expected Python function format. {All experiments use a batch size of $1$.} Following common practice in prior DLM decoding work, we fix the block size to $32$ and use $K=8$ clusters in the DPB unless otherwise specified. For each comparison, the backbone model, generation length, and decoding configuration are held fixed between the baseline and the prior-guided variant. In Fast-dLLM experiments, we integrate our method directly into its KV-cached parallel token commitment pipeline.

\paragraph{Prior sources.}
Priors are constructed from answer-free training questions without accessing evaluation answers. Specifically, GSM8K serves as the prior source for GSM8K, MATH-500, and Countdown, while MBPP serves as the source for MBPP and HumanEval. SQuAD~\citep{squad} is used as a general-domain reference. {Although MBPP and HumanEval may share functional
patterns, we find no exact textual duplicates between
the prior construction and evaluation queries.
No explicit functional deduplication is performed.}

\paragraph{Prior-bank construction and retrieval.}
Queries used for prior construction are represented by mean-pooling their input-token embeddings from the underlying DLM and partitioned into $K=8$ clusters via $k$-means. Each cluster stores a vocabulary-level Dirichlet prior estimated from the DLM predictions of its assigned queries. At inference time, a test query is embedded in the same space and matched to the nearest cluster centroid to retrieve the corresponding prior.

\begin{table}[t]
\centering
\caption{$\lambda$ settings across benchmarks and generation lengths.}
\label{tab:lambda_settings}
\small
\renewcommand{\arraystretch}{1.08}
\begin{tabular*}{0.7\columnwidth}{@{\extracolsep{\fill}}lccc@{}}
\toprule
Benchmark & 64 & 128 & 256 \\
\midrule
HumanEval & --  & 1.0  & 3.0 \\
GSM8K     & --  & 1.0  & 2.0 \\
MBPP      & --  & 13.0 & 2.0 \\
MATH-500  & --  & 1.0  & 5.0 \\
Countdown & 0.5 & 1.0  & 2.0 \\
\bottomrule
\end{tabular*}
\end{table}

\paragraph{Selection of $\lambda$.}
The parameter $\lambda$ controls the relative strength of the current DLM prediction in the Dirichlet posterior update. We select $\lambda$ separately for each benchmark and generation length on a small validation set and fix it for testing. Tab.~\ref{tab:lambda_settings} lists the values used in the main experiments; sensitivity to $\lambda$ is further analyzed in Fig.~\ref{fig:lambda_sensitivity}.

\paragraph{Computational and storage overhead.}
DPB is constructed offline prior to evaluation and introduces no additional DLM forward passes during inference. At test time, retrieval requires only mean pooling over input embeddings and a $K$-way centroid lookup ($K=8$ by default), while denoising applies a single vectorized gather-and-rescale operation to the model's top-1 confidence. As shown in Tab.~\ref{tab:dpb_storage} for GSM8K, the storage cost is low and scales approximately linearly with $K$.

\begin{table}[t]
\centering
\caption{Storage cost of the Dirichlet Prior Bank.}
\label{tab:dpb_storage}
\scriptsize
\setlength{\tabcolsep}{6pt}
\renewcommand{\arraystretch}{1.0}
\begin{tabular}{@{}lcccc@{}}
\toprule
$K$ & 1 & 4 & 8 & 16 \\
\midrule
Size & 0.524 MB & 2.1 MB & 4.2 MB & 8.4 MB \\
\bottomrule
\end{tabular}
\end{table}

\section{Additional Analysis of Denoising Dynamics}
\label{sec:additional_dynamics}

\subsection{Conditional Dependence Across Block Sizes}
\label{sec:additional_dependency}
To examine how the position-selection space affects conditional dependence
during decoding, we compare block sizes $32$, $64$, and $128$ while fixing the
generation length to $128$. Block size $32$ is the default configuration used
in the main experiments. Larger blocks allow the decoder to rank unresolved positions over a wider candidate set at each step. Note that the conditional-dependence scores in this analysis require additional intervention forward passes only for evaluation and are not used by \method{} during decoding.

\begin{figure*}[h]
    \centering

    \begin{subfigure}[t]{0.32\textwidth}
        \centering
        \includegraphics[width=\linewidth]
        {visualization/dep_kl_math500_20_block32.pdf}
        \caption{Block length $32$.}
        \label{fig:dep_kl_block32_app}
    \end{subfigure}
    \hfill
    \begin{subfigure}[t]{0.32\textwidth}
        \centering
        \includegraphics[width=\linewidth]
        {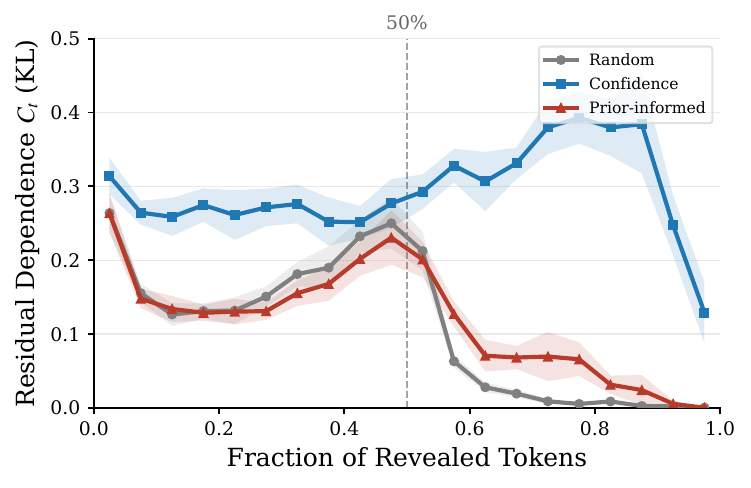}
        \caption{Block length $64$.}
        \label{fig:dep_kl_block64_app}
    \end{subfigure}
    \hfill
    \begin{subfigure}[t]{0.32\textwidth}
        \centering
        \includegraphics[width=\linewidth]
        {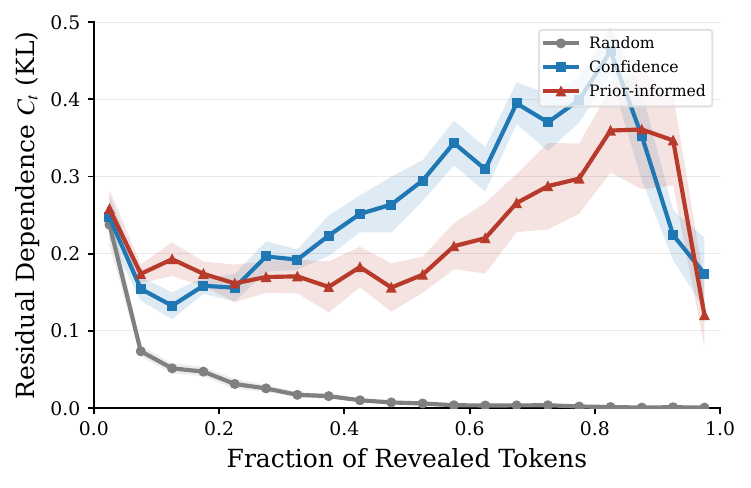}
        \caption{Block length $128$.}
        \label{fig:dep_kl_block128_app}
    \end{subfigure}

    \caption{
    Residual conditional dependence on MATH-500 under different block lengths.
    The generation length is fixed to $128$. Random, Confidence, and
    Prior-informed use the same reveal budget and underlying DLM predictions
    and differ only in the position-selection rule. Shaded regions denote
    standard errors. Lower $C_t$ indicates weaker conditional dependence among
    unresolved tokens.
    }
    \label{fig:dep_kl_all_blocks}
\end{figure*}

Fig.~\ref{fig:dep_kl_all_blocks} shows the dependence trajectories across
different block sizes. With block size $32$
(Fig.~\ref{fig:dep_kl_block32_app}), decoding proceeds through four blocks.
The transitions between blocks change the set of active unresolved positions,
resulting in a more non-monotonic trajectory. The difference between
Confidence and Prior-informed decoding is nevertheless visible over substantial
parts of the trajectory.

With block size $64$ (Fig.~\ref{fig:dep_kl_block64_app}), decoding requires
only two blocks and each reveal decision is made over a larger candidate set.
The separation between Confidence and Prior-informed decoding becomes more
pronounced, particularly in the later stages of denoising.

With block size $128$ (Fig.~\ref{fig:dep_kl_block128_app}), all unresolved
positions can be ranked jointly. Prior-informed decoding maintains lower
residual dependence than Confidence over most of the trajectory, indicating
that the benefit of prior-guided ordering becomes clearer when the decoder has
greater flexibility in selecting positions.

Random decoding is included only as a reference. Its low residual dependence
at some stages does not imply better generation quality, since $C_t$ measures
dependence among the remaining positions rather than the correctness of
revealed tokens.

Overall, Prior-informed decoding leaves lower residual dependence than
Confidence over substantial portions of the trajectory across all three block
sizes. The separation becomes more visible with larger blocks, where the
decoder has a wider set of unresolved positions to rank at each step.

\subsection{Prior-Weight Influence Across Denoising Stages}
We further analyze the relationship between Dirichlet
prior weight and cross-position influence during
denoising. At each stage, masked tokens are grouped
by prior-weight quartile, and we measure the average
confidence change induced at the remaining masked
positions after committing each token.
{Fig.~\ref{fig:prior_influence_additional} extends the MATH-500 analysis to four additional benchmarks, including HumanEval, GSM8K, MBPP, and Countdown.}

{Taken together, Figs.~\ref{fig:prior_influence}
and~\ref{fig:prior_influence_additional} show that the
correlation between prior weight and token influence
varies across tasks and denoising stages.
MATH-500, GSM8K, and Countdown exhibit noticeable positive
correlations at the initial stage. The positive
correlation persists at $25\%$ completion on MATH-500
but not on GSM8K, potentially reflecting differences
in problem complexity and reasoning patterns.
Positive correlations are observed on most benchmarks
during early denoising, whereas all five exhibit
non-positive correlations at $75\%$ completion.
These findings suggest that prior weight is a task-
and stage-dependent proxy for token informativeness
and motivate gradually reducing prior influence
during denoising. Note these task-dependent correlations provide mixed empirical support for the supporting-token hypothesis, while the lower residual pairwise dependence observed under \method{} is consistent with the theoretical intuition underlying Theorem A.1.}

\begin{figure*}[!t]
    \centering
    \phantomcaption
    \label{fig:prior_influence_additional}
    \begin{subfigure}{\textwidth}
        \centering
        \includegraphics[width=0.8\linewidth]
        {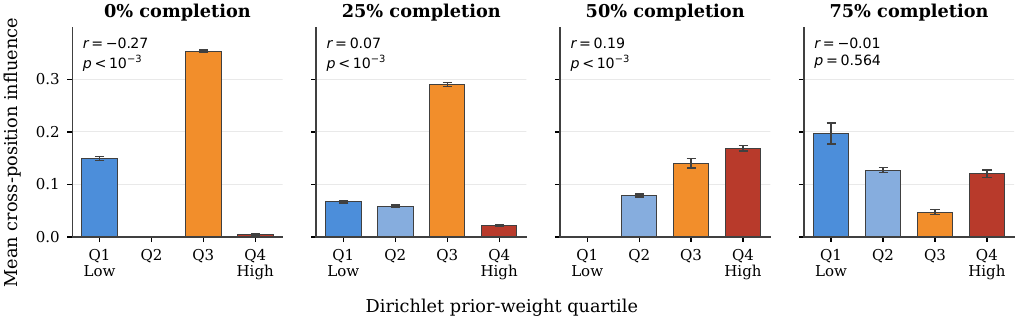}
        \caption{HumanEval}
        \label{fig:prior_influence_humaneval}
    \end{subfigure}

    \ContinuedFloat
    \centering

    \begin{subfigure}{\textwidth}
        \centering
        \includegraphics[width=0.8\linewidth]
        {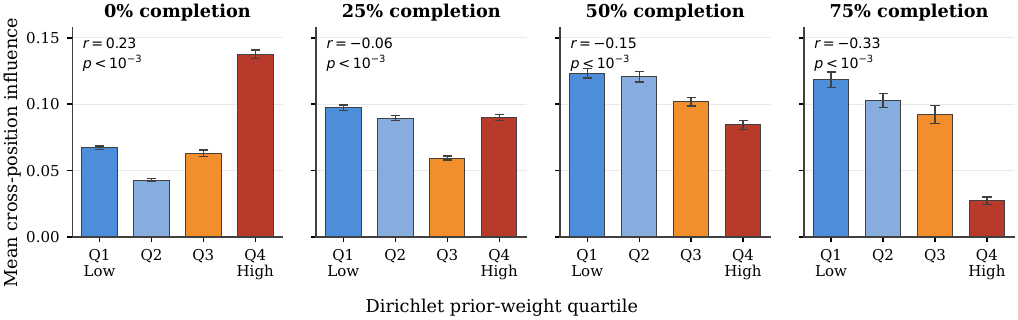}
        \caption{GSM8K}
        \label{fig:prior_influence_gsm8k}
    \end{subfigure}

    \begin{subfigure}{\textwidth}
        \centering
        \includegraphics[width=0.8\linewidth]
        {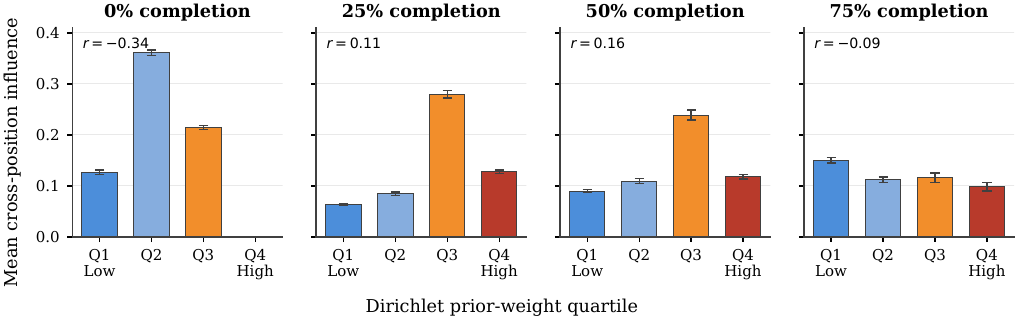}
        \caption{MBPP}
        \label{fig:prior_influence_mbpp}
    \end{subfigure}

    \begin{subfigure}{\textwidth}
        \centering
        \includegraphics[width=0.8\linewidth]
        {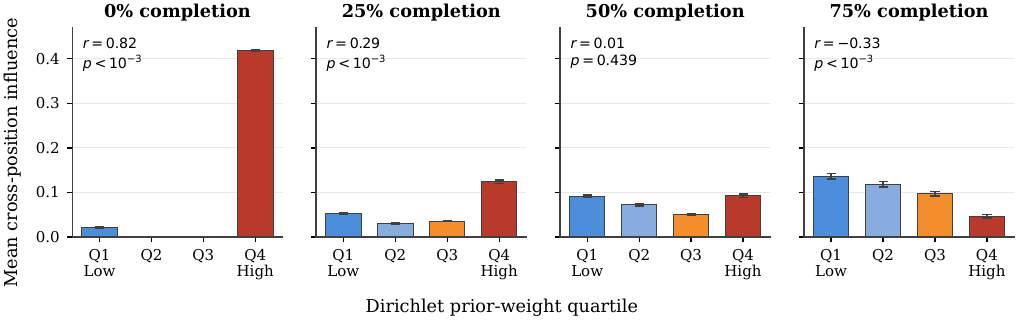}
        \caption{Countdown}
        \label{fig:prior_influence_countdown}
    \end{subfigure}

    \caption{
    Relationship between Dirichlet prior weight and influence
    on other masked tokens during denoising across four
    additional tasks, with generation length 128 and block
    length 32. Within each task, the four panels correspond
    to different denoising stages. Q1 and Q4 denote the lowest
    and highest prior-weight quartiles, respectively.
    Bars show the mean influence with standard error.
    }
\end{figure*}
\section{Ablation Studies}

\subsection{Full Quality-Efficiency Results}
\label{sec:quality_efficiency_full}

Tab.~\ref{tab:quality_efficiency_full} reports the complete results underlying
Fig.~\ref{fig:quality_efficiency}. Each entry shows generation quality followed
by the average number of inference steps in parentheses. All experiments use
generation length $128$.

\begin{table}[h]
\centering
\caption{
Full quality--efficiency results on HumanEval and GSM8K.
Values in parentheses denote the average number of inference steps.
}
\label{tab:quality_efficiency_full}
\scriptsize
\setlength{\tabcolsep}{2.5pt}
\renewcommand{\arraystretch}{1.08}

\begin{tabular}{@{}llcc@{}}
\toprule
Setting & Method & HumanEval Pass@1 (\%) & GSM8K Acc. (\%) \\
\midrule

\multirow{2}{*}{Fixed-step}
& LLaDA & {26.22} (128) & 69.98 (128) \\
& Ours  & 32.32 (128) & 71.11 (128) \\

\midrule

\multirow{2}{*}{$\tau=0.975$}
& LLaDA & 26.22 (70.5) & 70.28 (68.6) \\
& Ours  & 31.10 (54.1) & 70.74 (61.8) \\

\multirow{2}{*}{$\tau=0.950$}
& LLaDA & 26.22 (60.0) & 69.83 (60.8) \\
& Ours  & 29.27 (47.5) & 70.13 (55.7) \\

\multirow{2}{*}{$\tau=0.925$}
& LLaDA & 26.83 (53.9) & 69.67 (55.9) \\
& Ours  & 29.27 (43.2) & 70.58 (51.9) \\

\multirow{2}{*}{$\tau=0.900$}
& LLaDA & 27.44 (49.3) & 69.37 (52.1) \\
& Ours  & 28.66 (40.2) & 70.74 (48.5) \\

\multirow{2}{*}{$\tau=0.875$}
& LLaDA & 28.05 (46.2) & 69.22 (48.9) \\
& Ours  & 29.27 (38.1) & 70.20 (45.5) \\

\multirow{2}{*}{$\tau=0.850$}
& LLaDA & 27.44 (42.7) & 69.60 (46.1) \\
& Ours  & 28.05 (35.8) & 70.51 (43.0) \\

\multirow{2}{*}{$\tau=0.800$}
& LLaDA & 24.39 (32.3) & 68.99 (38.6) \\
& Ours  & 28.05 (37.7) & 68.69 (41.4) \\

\bottomrule
\end{tabular}
\end{table}

Across a range of $\tau$ values, prior-guided decoding achieves higher generation quality with fewer inference steps on both benchmarks.

\subsection{Alternative Heuristic Priors}
\label{alternative}
The vocabulary prior can be constructed from different lexical or linguistic
signals. To separate the contribution of DLM-derived predictive information
from simpler alternatives, alternative heuristic priors are considered:

\begin{itemize}

    \item \textbf{Uniform Prior.}
    All vocabulary tokens receive the same score,
    \[
        \pi_v^{\mathrm{uni}} = c,
        \qquad \forall v\in\mathcal V,
    \]
    where $c$ is constant across the vocabulary. This prior contains no
    token-specific information and serves as a neutral control.

    \item \textbf{POS Prior.} We construct two sparse linguistic priors based on part-of-speech (POS) categories using the NLTK POS tagger. The noun prior retains noun tokens (\texttt{NN}, \texttt{NNS}, \texttt{NNP}, and \texttt{NNPS}), while the verb prior retains verb tokens (\texttt{VB}, \texttt{VBD}, \texttt{VBG}, \texttt{VBN}, \texttt{VBP}, and \texttt{VBZ}). For each variant, we keep the 50 eligible tokens with the highest document frequency in the answer-free query corpus and assign them equal non-zero prior weight; all remaining vocabulary tokens receive zero weight. Document frequency is used only for token selection, rather than as the prior weight itself.

    \item \textbf{Frequency Prior.}
We consider two frequency-based priors constructed from the training set.
The \emph{Query Frequency Prior} accumulates tokenizer-token frequencies from
the answer-free training queries, while the \emph{Answer Frequency Prior}
uses the corresponding training answers. Both variants retain the same
query-conditioned clustering as the main method. Within each cluster, token
counts are accumulated from the selected text source and normalized across
the vocabulary. The answer-based variant is included as an answer-informed
reference for assessing whether direct answer statistics provide additional
benefit over query-only information.
For source $s\in\{\mathrm{query},\mathrm{answer}\}$, the frequency prior for
cluster $k$ is
\[
\pi_{k,v}^{(s)}
=
\frac{c_{k,v}^{(s)}}{\sum_{u\in\mathcal V} c_{k,u}^{(s)}},
\]
where $c_{k,v}^{(s)}$ denotes the number of occurrences of token $v$ in the
corresponding training texts assigned to cluster $k$.

\end{itemize}

\paragraph{Comparison of heuristic priors.}
All alternative priors are evaluated under fixed-step decoding with generation length $128$, block length $32$, and $\lambda=1$, while keeping the remaining decoding settings unchanged. The Uniform and POS priors are global, whereas the Query and Answer Frequency Priors use query-conditioned clustering with $K=8$. The two frequency variants differ only in whether token statistics are computed from training queries or training answers.

\begin{table}[h]
\centering
\caption{
Comparison of alternative heuristic priors under fixed-step decoding with
generation length $128$ and block length $32$.
}
\label{tab:heuristic_prior_comparison}
\scriptsize
\setlength{\tabcolsep}{4pt}
\renewcommand{\arraystretch}{1.08}

\begin{tabular}{@{}lcc@{}}
\toprule
Method & HumanEval Pass@1 (\%) & GSM8K Acc. (\%) \\
\midrule

LLaDA           & {26.22} & 69.98 \\
Uniform Prior   & 26.22 & 69.98 \\
POS Prior (Noun) & 26.22 & 70.13 \\
POS Prior (Verb) & 26.83 & 69.75 \\
Query Frequency Prior  & 27.44 & 70.74 \\
Answer Frequency Prior & 26.83 & \textbf{71.11} \\
\method            & \textbf{32.32} & \textbf{71.11} \\

\bottomrule
\end{tabular}
\end{table}

As shown in Tab.~\ref{tab:heuristic_prior_comparison}, the Uniform and POS priors provide little or inconsistent improvement over the vanilla decoder. The frequency-based priors are more competitive, although their gains remain task dependent. The Query Frequency Prior improves both benchmarks modestly, while the Answer Frequency Prior does not provide a consistent advantage over its query-based counterpart. In comparison, \method{} achieves the largest gain
on HumanEval while matching the best GSM8K accuracy.

\subsection{Effect of Prior Proximity}
\label{sec:prior_proximity}

\begin{figure}
    \centering
    \begin{subfigure}[t]{0.48\linewidth}
        \centering
        \includegraphics[width=\linewidth]{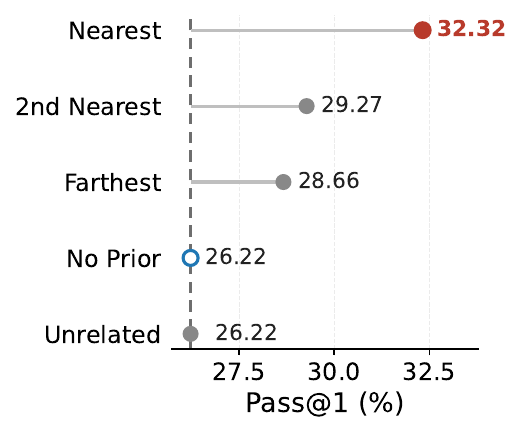}
        \label{fig:strategy_ablation_humaneval}
    \end{subfigure}
    \hfill
    \begin{subfigure}[t]{0.48\linewidth}
        \centering
        \includegraphics[width=\linewidth]{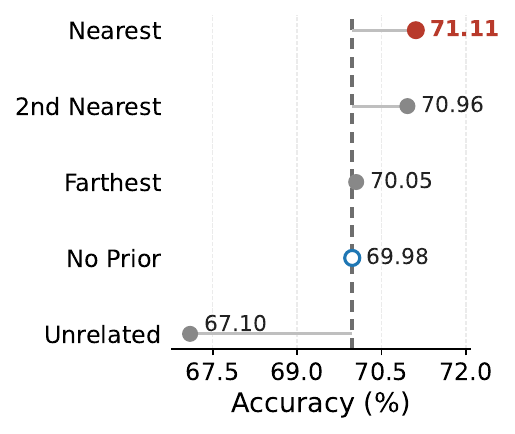}
        \label{fig:strategy_ablation_gsm8k}
    \end{subfigure}
    \vspace{-0.5cm}
    \caption{
        Effect of prior proximity on downstream performance. The dashed line denotes the no-prior baseline. \emph{Left:} HumanEval; \emph{Right:} GSM8K.} 
    \label{fig:strategy_ablation}
\end{figure}

To examine whether prior proximity predicts downstream
utility, we compare priors retrieved at different
distances from the target query.
As shown in Fig.~\ref{fig:strategy_ablation}, on
HumanEval, the nearest, second-nearest, and farthest
priors achieve Pass@1 scores of 32.32, 29.27, and
28.66, respectively, compared with 26.22 without a prior.
On GSM8K, an unrelated-domain prior reduces accuracy
from 69.98 to 67.10.
These results support retrieving task-relevant priors
through nearest-centroid matching rather than
arbitrary prior selection.

\subsection{Sensitivity to Prior-Bank Size}
\label{sec:prior_bank_size}

We examine the effect of prior-bank size by varying the
number of clusters $K$. As shown in
Tab.~\ref{tab:cluster_ablation}, performance remains
relatively stable across the tested configurations,
{with no consistent benefit from increasing the
number of clusters. A single cluster already yields
substantial gains on HumanEval.}

{Finer clustering may capture more specific question
types and their associated vocabulary patterns.
However, excessive partitioning reduces the number
of queries per cluster, potentially making the
estimated priors more susceptible to sampling noise,
particularly for smaller corpora. Given the approximately linear scaling of storage costs
(Tab.~\ref{tab:dpb_storage}), we adopt $K=8$ as a
practical compromise between prior granularity,
estimation reliability, and storage overhead.}

\begin{table}[t]
\centering
\scriptsize
\setlength{\tabcolsep}{4pt}
\renewcommand{\arraystretch}{1.08}
\caption{Sensitivity to the number of prior clusters across
downstream tasks. \textbf{Bold} and \underline{underlined}
values denote the best and second-best results, and
$^\dagger$ marks the setting used in the main experiments.}
\begin{tabular}{@{}lccccc@{}}
\toprule
$K$ & HumanEval & GSM8K & MBPP & MATH-500 & Countdown \\
\midrule

No prior
& 26.22
& 69.98
& \textbf{37.80}
& 30.80
& 37.89 \\

1
& \textbf{33.54}
& \underline{70.66}
& 36.40
& \underline{31.60}
& 40.62 \\

4
& 31.10
& 70.28
& 35.60
& \underline{31.60}
& \underline{41.02} \\

8$^\dagger$
& \underline{32.32}
& \textbf{71.11}
& \underline{37.20}
& 31.40
& \textbf{41.41} \\

16
& \underline{32.32}
& \underline{70.66}
& 36.60
& \textbf{31.80}
& 39.84 \\

\bottomrule
\end{tabular}

\label{tab:cluster_ablation}
\end{table}
\subsection{Hyperparameter Sensitivity}
\begin{figure*}[t]
    \centering
    \begin{subfigure}[t]{0.29\textwidth}
        \centering
        \includegraphics[width=\linewidth]
        {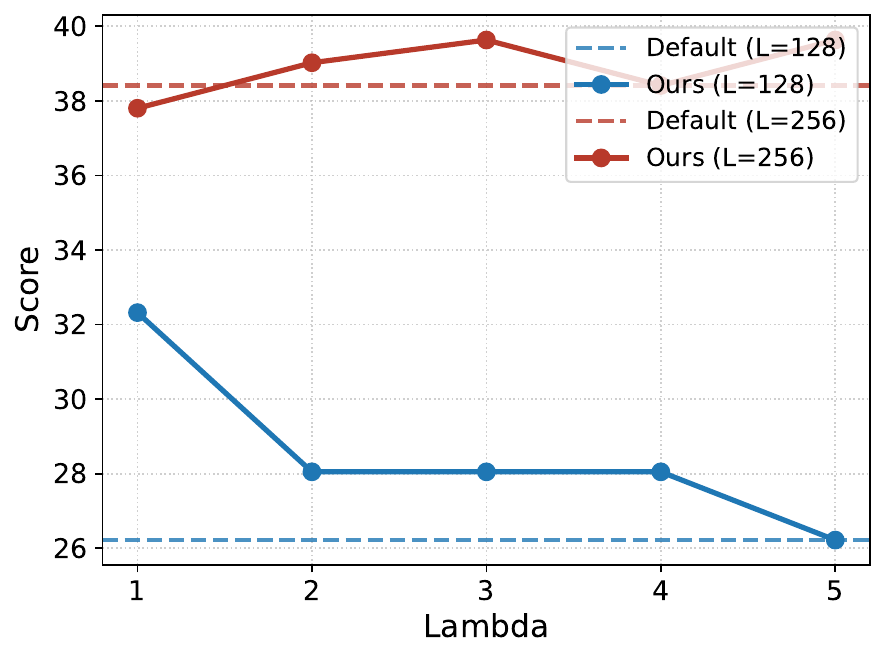}
        \caption{HumanEval}
        \label{fig:lambda_humaneval}
    \end{subfigure}
    \hfill
    \begin{subfigure}[t]{0.29\textwidth}
        \centering
        \includegraphics[width=\linewidth]
        {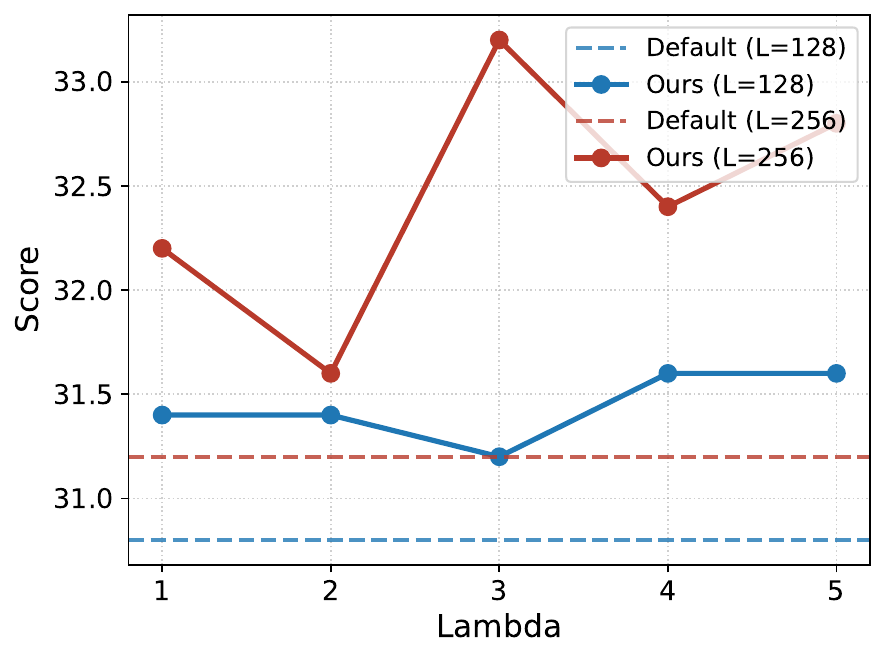}
        \caption{MATH-500}
        \label{fig:lambda_math500}
    \end{subfigure}
    \hfill
    \begin{subfigure}[t]{0.29\textwidth}
        \centering
        \includegraphics[width=\linewidth]
        {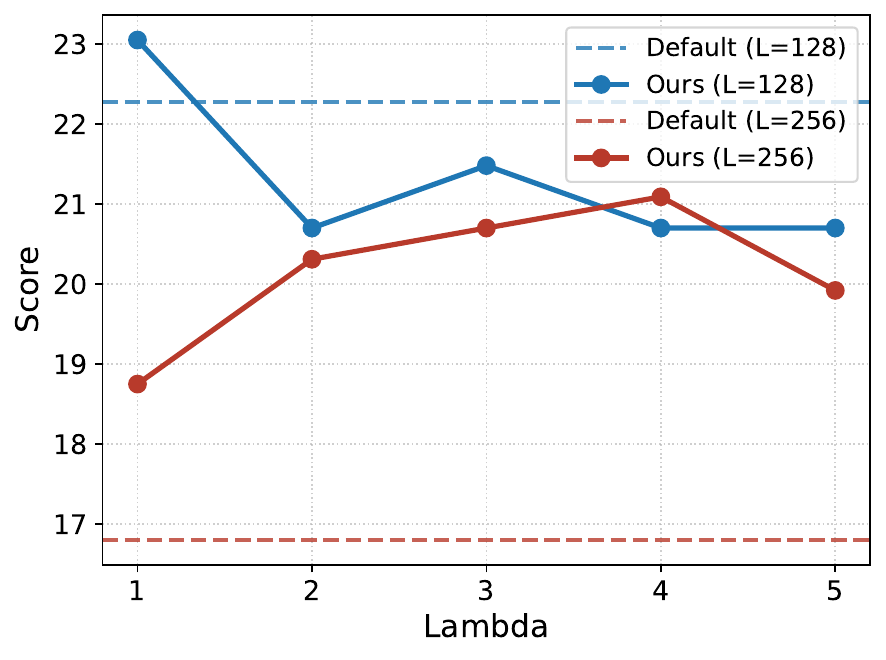}
        \caption{Countdown}
        \label{fig:lambda_countdown}
    \end{subfigure}
    \caption{Sensitivity to $\lambda$ across representative benchmarks and
    generation lengths.}
    \label{fig:lambda_sensitivity}
\end{figure*}

We further examine the sensitivity of \method{} to $\lambda$ across HumanEval,
MATH-500, and Countdown. Fig.~\ref{fig:lambda_sensitivity} shows that the
preferred value varies across tasks and generation lengths. HumanEval at length
$128$ is more sensitive to the prior strength, whereas MATH-500 and the longer
generation settings remain relatively stable over a broader range. This
variation supports selecting $\lambda$ separately for each setting using a
small validation set rather than adopting a single value across all tasks and
generation lengths.

\subsection{Qualitative Examples}
\label{sec:qualitative_examples}
\definecolor{casegray}{RGB}{58,58,58}
\definecolor{oursblue}{RGB}{25,70,180}
\definecolor{baselinered}{RGB}{190,40,40}

\definecolor{oursblueDark}{RGB}{15,45,135}
\definecolor{baselineredDark}{RGB}{145,25,25}
\newcommand{\redtokA}[1]{\textcolor{baselineredDark}{\mathbf{#1}}}
\newcommand{\redtokB}[1]{\textcolor{baselinered}{\mathbf{#1}}}
\newcommand{\redtokC}[1]{\textcolor{baselinered!85!white}{\mathbf{#1}}}
\newcommand{\redtokD}[1]{\textcolor{baselinered!70!white}{\mathbf{#1}}}

\newcommand{\bluetokA}[1]{\textcolor{oursblueDark}{\mathbf{#1}}}
\newcommand{\bluetokB}[1]{\textcolor{oursblue}{\mathbf{#1}}}
\newcommand{\bluetokC}[1]{\textcolor{oursblue!85!white}{\mathbf{#1}}}
\newcommand{\bluetokD}[1]{\textcolor{oursblue!70!white}{\mathbf{#1}}}

We provide qualitative examples across multiple benchmarks to illustrate how \method{} changes the reveal order and affects subsequent predictions. For each success case, we compare confidence-based decoding with \method{} and highlight the key supporting tokens that help resolve later predictions. We also include a failure case to illustrate a limitation of prior guidance.
\begin{casebox}{Success Case 1: GSM8K}

\textbf{Question:}
Josh decides to try flipping a house. He buys a house for \$80,000 and then
puts in \$50,000 in repairs. This increased the value of the house by 150\%.
How much profit did he make?

\medskip
\textbf{Response with Confidence Decoding:}

Step 1: Calculate the new value of the house after the repairs.

The original value of the house is \$80,000, and the repairs increased the
value by 150\%.

\[
\redtokA{\text{New value}}
=
\redtokB{80{,}000}
\;
\redtokC{\times}
\;
\redtokC{1.50}
=
\redtokD{120{,}000}.
\]

The total cost is
\[
80{,}000 + 50{,}000 = 130{,}000,
\]
so the resulting profit is
\[
120{,}000 - 130{,}000
=
\textcolor{baselinered}{\mathbf{-10{,}000}}.
\]

\medskip
\textbf{Response with \method{}:}

Step 1: Calculate the new value of the house after the repairs.

The original value of the house is \$80,000, and the repairs increased the
value by 150\%.

\[
\begin{aligned}
\bluetokA{\text{New value}}
&= \bluetokB{80{,}000}
   \; \bluetokB{+}
   \; \bluetokC{(1.50 \times}
   \; \bluetokB{80{,}000}
   \; \bluetokC{)} \\
&= \bluetokD{200{,}000}.
\end{aligned}
\]

The total cost is
\[
80{,}000 + 50{,}000 = 130{,}000,
\]
so the resulting profit is
\[
200{,}000 - 130{,}000
=
\textcolor{oursblue}{\mathbf{70{,}000}}.
\]

\medskip
\textbf{Observation:}
Color intensity indicates the decoding order, with darker tokens revealed
earlier and lighter tokens revealed later. In the baseline, the decoding
trajectory forms the incorrect relation $80{,}000 \times 1.50$, yielding
\$120,000. In contrast, \method{} reveals tokens that support retaining the
original \$80,000 and adding the 150\% increase, leading to the correct
intermediate value of \$200,000 and the correct final profit.

\end{casebox}

\begin{casebox}{Success Case 2: MATH-500}

\textbf{Question:}
Expand and simplify
\[
x(x(1+x)+2x)-3(x^2-x+2).
\]

\medskip
\textbf{Response with Confidence Decoding:}

\[
\begin{aligned}
& x(x(1+x)+2x)-3(x^2-x+2)\\
&=x(x^2+x+2x)-3(x^2-x+2)\\
&=x^3+x^2+2x^2-3x^2+3x-6\\
&=\boxed{\textcolor{baselinered}
{\mathbf{x^3+x^2+3x-6}}}.
\end{aligned}
\]

\medskip
\textbf{Response with \method{}:}

\[
\begin{aligned}
& x(x(1+x)+2x)-3(x^2-x+2)\\
&=x(x^2+3x)-3(x^2-x+2)\\
&=x^3+3x^2-3x^2+3x-6\\
&=x^3+0x^2+3x-6\\
&=\boxed{\textcolor{oursblue}
{\mathbf{x^3+3x-6}}}.
\end{aligned}
\]

\medskip
\textbf{Observation:}
The baseline correctly expands the expression but
incorrectly retains an extra $x^2$ term during the
final simplification. In contrast, \method{} explicitly
cancels the quadratic terms, leading to the correct
simplified expression.

\end{casebox}

\begin{casebox}{Success Case 3: HumanEval}

\textbf{Question:}
For a given number $n$, find the largest divisor of $n$ that is strictly
smaller than $n$.

\begin{verbatim}
>>> largest_divisor(15)
5
\end{verbatim}

\medskip
\textbf{Response with Confidence Decoding:}

\begin{verbatim}
def largest_divisor(n: int) -> int:
    for i in range(n, 0, -1):
        if n % i == 0:
            return i
    return 1
\end{verbatim}

The baseline starts the search from
\textcolor{baselinered}{\textbf{$n$}}. Since $n$ always divides itself, the
function immediately returns $n$, violating the requirement that the divisor
must be smaller than $n$.

\medskip
\textbf{Response with \method{}:}

\begin{verbatim}
def largest_divisor(n: int) -> int:
    if n == 1:
        return 1
    i = n - 1
    while i > 0:
        if n % i == 0:
            return i
        i -= 1
    return 1
\end{verbatim}

\method{} instead starts the search from
\textcolor{oursblue}{\textbf{$n-1$}}, correctly enforcing the strict
upper-bound constraint and returning the largest proper divisor.

\medskip
\textbf{Observation:}
The two generations differ in a critical boundary decision. Confidence-based
decoding uses $n$ as the initial search point and therefore returns the input
itself, whereas \method{} uses $n-1$ and correctly excludes $n$ from the
candidate divisors. For example, the baseline returns $3$ for
\texttt{largest\_divisor(3)}, while \method{} correctly returns $1$.

\end{casebox}

\begin{casebox}{Success Case 4: Countdown}

\textbf{Question:}
Using the numbers $69$, $31$, and $78$, construct an arithmetic expression
that equals $40$. Use each number exactly once.

\medskip
\textbf{Response with Confidence Decoding:}

The confidence-based decoder produces
\[
\textcolor{baselinered}{\mathbf{(69 + 31) - 78}},
\]
with the reasoning
\[
69 + 31 = 100,
\qquad
100 - 78 = \textcolor{baselinered}{\mathbf{22}}.
\]
Thus, although all three numbers are used exactly once, the generated
expression does not reach the target value of $40$.

\medskip
\textbf{Response with \method{}:}

\method{} instead produces
\[
\textcolor{oursblue}{\mathbf{78 - 69 + 31}},
\]
which gives
\[
78 - 69 = 9,
\qquad
9 + 31 = \textcolor{oursblue}{\mathbf{40}}.
\]
The resulting expression uses each number exactly once and reaches the target
value.

\medskip
\textbf{Observation:}
The baseline produces a plausible intermediate calculation but fails to satisfy
the target value. In contrast, \method{} forms a more suitable intermediate
structure, leading to a valid expression that satisfies the global arithmetic
constraint.

\end{casebox}
\begin{casebox}{Failure Case: HumanEval}

\textbf{Question:}
Return all prefixes of the input string from shortest to longest.

\begin{verbatim}
>>> all_prefixes('abc')
['a', 'ab', 'abc']
\end{verbatim}

\medskip
\textbf{Response with Confidence Decoding:}

\begin{verbatim}
def all_prefixes(string: str) -> List[str]:
    result = []
    for i in range(len(string)):
        result.append(string[:i+1])
    return result
\end{verbatim}

The confidence-based decoder correctly includes the current character at each
step and returns all prefixes from shortest to longest.

\medskip
\textbf{Response with \method{}:}

\begin{verbatim}
def all_prefixes(string: str) -> List[str]:
    result = []
    for i in range(len(string)):
        result.append(string[:i])
    return result
\end{verbatim}

The generated implementation follows the correct overall structure but uses
\texttt{string[:i]} instead of \texttt{string[:i+1]}. As a result,
\texttt{all\_prefixes('abc')} produces
\textcolor{baselinered}{\textbf{['', 'a', 'ab']}}
instead of \textbf{['a', 'ab', 'abc']}.

\medskip
\textbf{Observation:}
This example illustrates a failure mode of prior-guided decoding. Although
\method{} preserves the correct high-level program structure, the reveal order
leads to an off-by-one error in the slice boundary. This suggests that prior
guidance does not always improve fine-grained, instance-specific code
dependencies.

\end{casebox}

\end{document}